%% file: main.tex
\documentclass[11pt]{article}
\usepackage[preprint]{acl}
\usepackage{times}
\usepackage{latexsym}
\usepackage[T1]{fontenc}
\usepackage[utf8]{inputenc}
\usepackage{microtype}
\usepackage{amsmath,amssymb,amsthm,mathtools}
\usepackage{booktabs,graphicx,multirow,enumitem}
\usepackage{url}
\usepackage{placeins}

\newcommand{\E}{\mathbb{E}}
\newcommand{\method}{\textsc{Revise}}
\newtheorem{proposition}{Proposition}
\title{Does Each Fine-Tuning Run Need Its Own Data Selection Strategy?}
\author{
  \textbf{Xiyang Zhang\textsuperscript{1,2}},
  \textbf{Hongzhi Wang\textsuperscript{1}\thanks{Corresponding author.}}\\
  \textsuperscript{1}Faculty of Computing, Harbin Institute of Technology, Harbin, China \\
  \textsuperscript{2}Zhongguancun Academy, Beijing, China\\
  \\
  \texttt{s-zhangxiy24@bza.edu.cn}, \texttt{wangzh@hit.edu.cn}\\
}
\begin{document}
\maketitle

\begin{abstract}
Under a fixed fine-tuning budget, the choice of training examples affects both what a language model learns and what it forgets. Some selectors use the model's predictions to choose a rule for ranking examples. A selector can outperform a uniform draw over rules simply by favoring one that works well across runs. That comparison leaves open how much the selector gains by matching rules to individual runs. We measure this gain by exchanging final choices among seven rules, preserving their frequencies while each model ranks its own examples. On science questions held out from selection, most of the pooled gain survives the exchange, though the estimated share differs between medicine and law.
\end{abstract}

\section{Introduction}
\label{sec:introduction}
A language model learning to identify the holding of a court opinion can help select its own training cases. With a limited budget, the aim is to choose cases that improve performance on new opinions while preserving skills that fine-tuning can erode \citep{kotha2024forgetting,harmon2026mapping}. Even a simple selection rule can adapt as training proceeds. For instance, a rule that favors low perplexity may rank a case higher once the model has learned to predict the holdings of similar cases.
\begin{figure}[!t]
\centering
\includegraphics[width=\columnwidth]{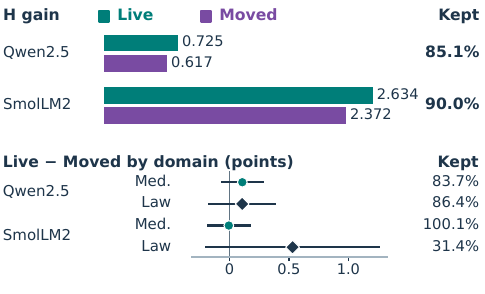}
\caption{\textbf{Exchanging strategies across runs.} The bars show gains over choosing a strategy uniformly at random on held-out science questions ($H$). Live uses the run's own choice and Moved uses another run's choice. Kept divides the mean Moved gain by the mean Live gain. Below, points show Live minus Moved by domain with 95\% intervals.}
\label{fig:matching}
\end{figure}

Estimates of how training examples influence predictions \citep{koh2017understanding,pruthi2020tracin} can guide data selection for a target task \citep{xia2024less,lin2026prism}. During training, selectors can revise the scores of individual examples \citep{koh2025adastar,tang2025middo,gan2026dynamics} or adjust the weights of competing strategies \citep{wang2026gaia}. Trying several strategies on every run takes time, yet the benefit is hard to assess. A selector that usually favors low perplexity but occasionally switches to confidence may outperform a uniform draw over strategies simply because low perplexity works well across runs. The comparison leaves open how much the selector gains by switching in the right runs.

In this paper, we isolate the value of matching a strategy to a particular run. Consider two runs that see the same pool in different orders. One chooses low perplexity and the other chooses confidence. We exchange their choices. The first model now ranks its own cases by confidence and the second by perplexity. Each strategy is used just as often as before, so the change in average performance measures the value of the original pairing.

The two models need not disagree about which strategy works best. Suppose both would score higher with low perplexity, but the first would gain more from it. If each strategy is used once, assigning low perplexity to the first run raises the average score.

We use short training trials to choose among seven strategies in the final round of medical and legal fine-tuning. Training on each candidate block separately gives exact scores for each exchange. A single balanced exchange estimates the same matching gain at lower cost. Each run gives and receives one choice, so it finishes at most two blocks. We give extra weight to science questions answered correctly at warm-up. Most of the pooled gain over uniform choice survives reassignment (Figure~\ref{fig:matching}). For SmolLM2 the estimated share ranges from nearly the entire gain in medicine to less than half in law.

Each round of selection shapes the model that ranks the next batch of examples. In a separate experiment, we exchange the first choices, train on the resulting examples and let each updated model rank the next window. This often changes which strategy it selects next.

We make three contributions.
\begin{itemize}[leftmargin=*,itemsep=1pt,topsep=2pt]
\item We introduce a control that exchanges strategies across runs while preserving their frequencies and each run's candidate blocks.
\item We measure how the matching gain varies across domains and trace how an early choice changes the next decision.
\item We prove that one balanced exchange estimates the matching gain without bias and requires at most one extra branch per run after local trials.
\end{itemize}
\section{Related Work}
\label{sec:related}
\paragraph{Adaptive fine-tuning.}
The value of an example can depend on the rest of the subset \citep{killamsetty2021gradmatch,dai2025bids} and optimizer state \citep{xia2024less,fan2026optiselect}. Online methods update utilities \citep{fan2026daisy}, sampling probabilities \citep{zhong2026dovas} or loss weights \citep{zhao2026online}. Targeted replay \citep{jin2025lowrank} and gradient constraints \citep{jung2026safedrift,zhang2026ogs} aim to limit forgetting. \citet{nayak2026critical} separate representations from selection algorithms. We vary which run uses each strategy.

\paragraph{Predicting data value.}
Data attribution predicts the effects of training on subsets \citep{ilyas2022datamodels,park2023trak,engstrom2024dsdm,min2026grasp}. Feedback guides the search for mixtures \citep{liu2025regmix,chen2026duet} and policies \citep{wu2026autoselection,kang2026curation}. Scorers can overrate top choices \citep{gondara2026jev}. To distinguish decision quality \citep{elmachtoub2022spo} from ranking accuracy \citep{vary2026efficient}, we train on the selected data and compare the resulting models on held-out questions.

\paragraph{Evaluating adaptive decisions.}
\citet{imai2023experimental} study individualized decisions at a fixed treatment rate. \citet{yadlowsky2025evaluating} evaluate rankings across rates. We fix strategy counts while each run ranks its own examples.

\section{Method}
\label{sec:method}
\begin{figure*}[t]
\centering
\includegraphics[width=\textwidth]{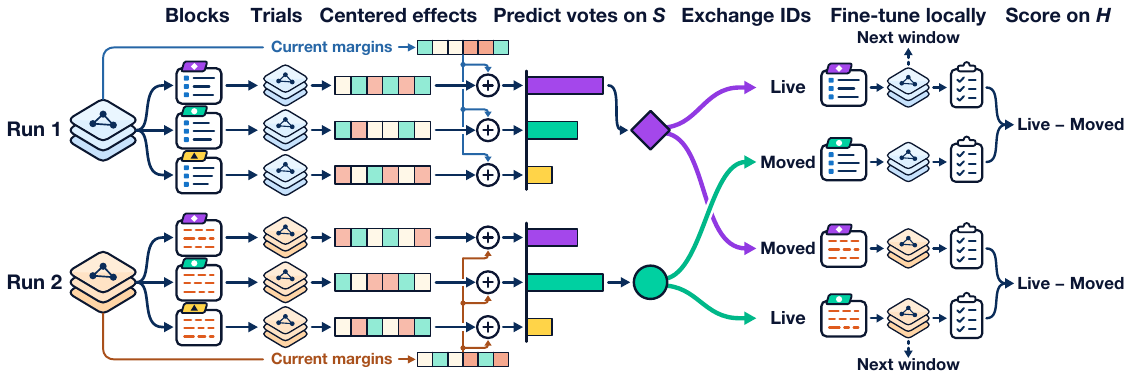}
\caption{\textbf{Two runs from different pairs exchange strategies.} Colored tabs identify selection rules. Trial effects are changes in answer margins relative to the mean trial (mint for positive, white for zero, orange for negative). Each run picks the rule with the most predicted votes on $S$. Run 1 uses its own purple rule under Live and Run 2's green rule under Moved. Both branches start from Run 1's model and window. The selected examples can differ.}
\label{fig:method}
\end{figure*}

Runs see a shared pool in different orders and select half the examples in each of two windows. We fix the first choice, exchange second-window strategies chosen by short trials and compare final scores (Figure~\ref{fig:method}).

\subsection{Choosing the next training block}
In run $r$, each of $K$ strategies ranks the examples in the window and proposes a block $D_{ri}$ with the same label and format quotas. We use science questions $S$ for selection and a separate set $H$ for evaluation.

\paragraph{Short trials.}

Trials start from the same model and optimizer state within a run. Each covers half a block. For question $z$, let $m^r_{zf}$ be the correct answer's logit minus a rival's before the trial. The index $f$ ranges over rivals and formats. Let $m_i^{r,t}$ collect these margins after $t$ steps on block $i$. For each margin we subtract the mean across trials and add the difference to the starting value,
\begin{equation}
 \widehat m^r_i=m^r+\left(m^{r,t}_i-\frac{1}{K}\sum_{a=1}^K m^{r,t}_a\right).
 \label{eq:contrast}
\end{equation}
\emph{Live} uses these forecasts. Centering preserves the order of the trials on each margin but can change which margins clear zero. \emph{Direct} uses the trial margins without centering.

\paragraph{Choosing the winner.}
We extend the worst accuracy criterion of \citet{goliakova2025metric} from option permutations to three formats (letters, reordered options and digits). A question earns a vote if the correct answer beats every rival in every format. The predicted vote total is
\begin{equation}
 U_{ri}=\sum_{z\in S} w_z\boldsymbol 1\{\min_f\widehat m^r_{izf}>0\}.
 \label{eq:vote}
\end{equation}
A question counts twice ($w_z=2$) if the model answered it correctly in every format just after warm-up. Others count once. We choose $j_r=\arg\max_i U_{ri}$, breaking ties in proposal order. The same winning rule can select different examples in different runs.

\subsection{Exchanging the winning strategies}
Let $g_{ri}$ be the measured score after run $r$ trains on the full block $D_{ri}$. Live scores $g_{rj_r}$. Under \emph{Moved}, run $r$ adopts the strategy $j_s$ chosen by another run $s$. Its score $g_{rj_s}$ comes from the same starting model and window as Live.

We group $N=2P$ runs per domain into $P\ge2$ pairs for a separate experiment in which partners share predictions. To keep that source of feedback separate, we take donors from the set $\mathcal D_r$ of runs outside $r$'s pair. Moved averages over these donors, $c_r=|\mathcal D_r|^{-1}\sum_{s\in\mathcal D_r}g_{rj_s}$. Uniform gives each strategy equal probability, $u_r=K^{-1}\sum_i g_{ri}$. Thus
\begin{equation}
g_{rj_r}-u_r=\underbrace{g_{rj_r}-c_r}_{\text{matching}}+
\underbrace{c_r-u_r}_{\text{gain after exchange}}.
\label{eq:order}
\end{equation}
Averaging the first term over runs gives the \emph{matching gain}. Every run contributes equally often as a donor, so Moved preserves the overall frequency of each strategy. The second term measures how much of the gain remains at those frequencies. For unpaired runs we exclude only $r$ itself.

\paragraph{Room for better matches.}
To gauge how much a better match could help, we find the best reassignment of the observed winners on a question set $T$, allowing every permutation,
\begin{equation}
 \pi_T\in\arg\max_{\pi}\sum_{r=1}^N g^T_{rj_{\pi(r)}}.
 \label{eq:ceiling}
\end{equation}
For $T=H$ this gives an upper bound on $H$ at the observed frequencies. For $T=S$ we use the final scores on the selection questions and measure how well the assignment transfers to $H$.

\subsection{A single balanced exchange}
Computing Moved exactly can require finishing every trial. A single balanced exchange assigns each winner once, preserving strategy counts in every draw. Number pairs from zero and label their two members $i=0,1$. Draw a common shift $h$ uniformly from $1,\ldots,P-1$ and flip a fair coin $t$ independently. Run $(b,i)$ takes its strategy from
\begin{equation}
 \pi_{ht}(b,i)=((b+h)\bmod P,\ i\oplus t).
 \label{eq:plan}
\end{equation}
We shift the pairs cyclically and reverse the two positions if $t=1$. Each run finishes its own winner and the assigned block, training once if they coincide.

\section{Theoretical Analysis}
\label{sec:guarantee}
\begin{proposition}[Balanced exchange]\label{prop:match}
For fixed outcomes, let $M$ denote the mean matching gain in Equation~\ref{eq:order}. Every plan in Equation~\ref{eq:plan} preserves all win counts, and
\[
 \widehat M=\frac1N\sum_r(g_{rj_r}-g_{rj_{\pi_{ht}(r)}}),\qquad
 \E\widehat M=M.
\]
If $g_{ri}=\alpha_r+\beta_i$ on winning strategies, every plan returns zero.
\end{proposition}
Each donor appears once per plan, so the shared strategy effects $\beta_i$ cancel. Across plans, each run receives every eligible donor exactly once. Its expected score is therefore $c_r$. Appendix~\ref{app:match} gives the proof and sampling variance.

\section{Experiments}
\label{sec:experiments}
\begin{table*}[!t]\centering\footnotesize
\setlength{\tabcolsep}{1.6pt}
\begin{tabular*}{\textwidth}{@{\extracolsep{\fill}}llrrrrrr@{}}\toprule
Model & Outcome & Live gain & Moved gain & Kept & Moved $-$ Live$/2$ [95\% CI] & Match [95\% CI] & Fit on $S$\\\midrule
Qwen2.5 & $S$ & \textbf{1.084} & .933 & 86.0\% & $.391\,[.115,.666]$ & $.151\,[-.143,.446]$ & 1.453\\
 & $H$ & \textbf{.725} & .617 & 85.1\% & $.255\,[.090,.420]$ & $.108\,[-.062,.278]$ & .729\\
 & Orig. &  $\mathbf{.205}$ & $.131$ & 64.0\% & $.029\,[-.033,.091]$ & $.074\,[-.074,.222]$ & .134\\
 & Tests & 1.408 & \textbf{1.491} & 105.9\% & $.787\,[.432,1.143]$ & $-.083\,[-.307,.140]$ & 1.573\\
SmolLM2 & $S$ & \textbf{3.632} & 3.352 & 92.3\% & $1.536\,[1.192,1.881]$ & $.279\,[-.170,.729]$ & 3.974\\
 & $H$ & \textbf{2.634} & 2.372 & 90.0\% & $1.054\,[.716,1.393]$ & $.263\,[-.090,.615]$ & 2.709\\
 & Orig. &  $\mathbf{1.636}$ & $1.510$ & 92.3\% & $.692\,[.513,.870]$ & $.126\,[-.158,.410]$ & 1.758\\
 & Tests & 4.435 & \textbf{4.454} & 100.4\% & $2.237\,[2.002,2.471]$ & $-.019\,[-.353,.315]$ & 4.642\\
\midrule
Model & Warm-up & Live score & Moved score & \multicolumn{2}{r}{Match [95\% CI]} & Med. match & Law match\\\midrule
Qwen2.5 & Correct &  $\mathbf{94.54}$ & $94.46$ & \multicolumn{2}{r}{$.072\,[-.118,.262]$} & $.149$ & $-.005$\\
 & Missed &  $\mathbf{29.51}$ & $29.31$ & \multicolumn{2}{r}{$.201\,[-.082,.485]$} & $.000$ & $.403$\\
SmolLM2 & Correct &  $\mathbf{88.16}$ & $87.46$ & \multicolumn{2}{r}{$.696\,[.054,1.338]$} & $.000$ & $1.393$\\
 & Missed &  $\mathbf{34.90}$ & $34.74$ & \multicolumn{2}{r}{$.165\,[-.238,.567]$} & $-.007$ & $.336$\\
\midrule
Model & Loss $>.5$ & Worst & Best on $H$ & Captured & All donors & Other model & No EL2N\\\midrule
Qwen2.5 & 41/240 & 2.39 & 1.009 & 27.4\% & .620 & .261 & 69.5\%\\
SmolLM2 & 52/240 & 4.40 & 2.972 & 43.7\% & 2.404 & 1.647 & 80.7\%\\
\bottomrule\end{tabular*}
\caption{\textbf{Exchanging the final choice among seven strategies (Wide).} The top panel gives gains over Uniform in points. Bold compares Live with Moved. Match is Live minus Moved. Kept is the ratio of pooled gains (Moved/Live). Fit on $S$ uses assignments optimal in hindsight on $S$, averaging ties. The middle panel splits $H$ by correctness at warm-up. The bottom panel gives losses relative to Live on $H$ over 240 exchanges. Best on $H$ is the maximum gain over Uniform at fixed frequencies. Captured is the fraction of the gap from Moved to this bound that Live closes. We also report Moved gains including self and partner (All donors) or using the other model's winners, and Kept without EL2N.}
\label{tab:pilot}
\end{table*}

\begin{table*}[t]\centering\footnotesize
\setlength{\tabcolsep}{.8pt}
\begin{tabular*}{\textwidth}{@{\extracolsep{\fill}}ll*{5}{r@{\,}l}@{}}\toprule
Model & Strategy & \multicolumn{2}{c}{Held-out $H$} & \multicolumn{2}{c}{Orig.} & \multicolumn{2}{c}{Tests} & \multicolumn{2}{c}{Medical acc.} & \multicolumn{2}{c}{Legal F1}\\\midrule
Qwen2.5 & Live & 76.61 & & 73.43 & & 52.43 & & 46.45 & & 73.60 &\\
 & Moved & 76.51 & {\scriptsize[\textminus{}.28,.06]} & 73.35 & {\scriptsize[\textminus{}.22,.07]} & 52.52 & {\scriptsize[\textminus{}.14,.31]} & 46.57 & {\scriptsize[\textminus{}.11,.33]} & 73.59 & {\scriptsize[\textminus{}.25,.22]}\\
 & Random & 76.12 & {\scriptsize[\textminus{}.88,\textminus{}.10]} & 73.26 & {\scriptsize[\textminus{}.28,\textminus{}.04]} & 51.00 & {\scriptsize[\textminus{}1.98,\textminus{}.89]} & 46.95 & {\scriptsize[\textminus{}.03,1.02]} & 73.51 & {\scriptsize[\textminus{}.51,.32]}\\
 & Confidence & 76.63 & {\scriptsize[\textminus{}.24,.26]} & 73.41 & {\scriptsize[\textminus{}.11,.08]} & \textbf{53.17} & {\scriptsize[\textminus{}.03,1.51]} & 46.19 & {\scriptsize[\textminus{}.49,\textminus{}.03]} & 73.59 & {\scriptsize[\textminus{}.25,.22]}\\
 & PPL & \textbf{76.72} & {\scriptsize[\textminus{}.10,.31]} & \textbf{73.49} & {\scriptsize[\textminus{}.15,.28]} & 52.94 & {\scriptsize[\textminus{}.23,1.25]} & 46.16 & {\scriptsize[\textminus{}.68,.09]} & 73.49 & {\scriptsize[\textminus{}.33,.11]}\\
 & Entropy & 75.95 & {\scriptsize[\textminus{}1.03,\textminus{}.29]} & 73.36 & {\scriptsize[\textminus{}.35,.21]} & 51.31 & {\scriptsize[\textminus{}1.86,\textminus{}.38]} & 46.92 & {\scriptsize[\textminus{}.07,1.00]} & 73.68 & {\scriptsize[\textminus{}.33,.48]}\\
 & Least conf. & 75.88 & {\scriptsize[\textminus{}1.03,\textminus{}.44]} & 73.34 & {\scriptsize[\textminus{}.34,.17]} & 51.39 & {\scriptsize[\textminus{}1.88,\textminus{}.22]} & 46.91 & {\scriptsize[\textminus{}.10,1.02]} & \textbf{73.74} & {\scriptsize[\textminus{}.25,.51]}\\
 & RDS & 76.26 & {\scriptsize[\textminus{}.75,.05]} & 73.35 & {\scriptsize[\textminus{}.35,.20]} & 51.21 & {\scriptsize[\textminus{}2.24,\textminus{}.20]} & 46.91 & {\scriptsize[\textminus{}.08,1.00]} & 73.70 & {\scriptsize[\textminus{}.21,.40]}\\
 & EL2N & 73.66 & {\scriptsize[\textminus{}3.39,\textminus{}2.52]} & 72.34 & {\scriptsize[\textminus{}1.61,\textminus{}.57]} & 46.16 & {\scriptsize[\textminus{}7.40,\textminus{}5.15]} & \textbf{47.21} & {\scriptsize[.37,1.14]} & 73.43 & {\scriptsize[\textminus{}.52,.17]}\\
\midrule
SmolLM2 & Live & \textbf{44.60} & & \textbf{57.40} & & 27.34 & & 37.89 & & 68.87 &\\
 & Moved & 44.34 & {\scriptsize[\textminus{}.62,.09]} & 57.27 & {\scriptsize[\textminus{}.41,.16]} & 27.35 & {\scriptsize[\textminus{}.31,.35]} & 37.90 & {\scriptsize[\textminus{}.10,.13]} & 68.82 & {\scriptsize[\textminus{}.17,.08]}\\
 & Random & 42.39 & {\scriptsize[\textminus{}2.67,\textminus{}1.76]} & 55.67 & {\scriptsize[\textminus{}2.34,\textminus{}1.12]} & 21.72 & {\scriptsize[\textminus{}6.61,\textminus{}4.63]} & 37.93 & {\scriptsize[\textminus{}.26,.35]} & 68.79 & {\scriptsize[\textminus{}.39,.23]}\\
 & Confidence & 44.46 & {\scriptsize[\textminus{}.66,.39]} & 57.13 & {\scriptsize[\textminus{}.69,.15]} & \textbf{28.23} & {\scriptsize[\textminus{}.09,1.88]} & 37.89 & {\scriptsize[\textminus{}.06,.07]} & 68.68 & {\scriptsize[\textminus{}.40,.03]}\\
 & PPL & 43.98 & {\scriptsize[\textminus{}1.12,\textminus{}.11]} & 56.89 & {\scriptsize[\textminus{}1.19,.17]} & 27.77 & {\scriptsize[\textminus{}.53,1.41]} & 37.93 & {\scriptsize[\textminus{}.20,.28]} & 68.41 & {\scriptsize[\textminus{}.83,\textminus{}.09]}\\
 & Entropy & 43.06 & {\scriptsize[\textminus{}2.13,\textminus{}.96]} & 56.39 & {\scriptsize[\textminus{}1.47,\textminus{}.55]} & 23.44 & {\scriptsize[\textminus{}4.78,\textminus{}3.02]} & \textbf{38.12} & {\scriptsize[\textminus{}.07,.55]} & \textbf{68.97} & {\scriptsize[\textminus{}.07,.27]}\\
 & Least conf. & 43.23 & {\scriptsize[\textminus{}1.95,\textminus{}.79]} & 56.65 & {\scriptsize[\textminus{}1.03,\textminus{}.46]} & 23.50 & {\scriptsize[\textminus{}4.75,\textminus{}2.92]} & 38.07 & {\scriptsize[.05,.33]} & 68.93 & {\scriptsize[\textminus{}.11,.24]}\\
 & RDS & 42.34 & {\scriptsize[\textminus{}2.80,\textminus{}1.72]} & 55.82 & {\scriptsize[\textminus{}2.08,\textminus{}1.08]} & 21.31 & {\scriptsize[\textminus{}7.29,\textminus{}4.76]} & 37.80 & {\scriptsize[\textminus{}.54,.37]} & 68.86 & {\scriptsize[\textminus{}.17,.16]}\\
 & EL2N & 34.29 & {\scriptsize[\textminus{}11.34,\textminus{}9.27]} & 51.79 & {\scriptsize[\textminus{}6.56,\textminus{}4.66]} & 14.34 & {\scriptsize[\textminus{}13.97,\textminus{}12.03]} & 37.23 & {\scriptsize[\textminus{}1.36,.04]} & 68.58 & {\scriptsize[\textminus{}.52,\textminus{}.06]}\\
\bottomrule\end{tabular*}
\caption{\textbf{Scores by strategy (\%).} Bold marks the best score per model and metric, including ties at the displayed precision. Brackets give paired 95\% intervals for each strategy minus Live in points. Orig. and Tests score the same science questions under the original prompt and jointly across five formats.}
\label{tab:fixed}
\end{table*}
\subsection{Setup}
\paragraph{Models and tasks.}
We fine-tune Qwen2.5-1.5B-Instruct \citep{yang2024qwen25} and SmolLM2-1.7B-Instruct \citep{benallal2025smollm} separately on CaseHOLD \citep{zheng2021casehold} and MedMCQA \citep{pal2022medmcqa}. Both start with a LoRA adapter \citep{hu2022lora} trained on 512 medical examples. Each run then trains on a prefix of 4,096 examples from a shuffled domain pool of 8,192 and selects 512 examples from each of the next two windows of 1,024.

\paragraph{Science and domain scores.}
We split the ARC-Challenge training bank \citep{clark2018arc} by stem into $S$ (559) and $H$ (560). The bank informed development, but only $S$ guides either choice. Since option order and labels affect predictions \citep{pezeshkpour2024order,yang2025option,nowak2026abcd}, we score both sets by weighted accuracy across formats (Equation~\ref{eq:vote}). We average complete-answer accuracy equally over the full ARC-Challenge and OpenBookQA (OBQA) tests \citep{mihaylov2018openbook}. \emph{Orig.} uses the original prompt. \emph{Tests} requires success in all three selection formats plus option text and a reworded prompt. Appendix~\ref{app:overlapbound} bounds the effect of nine overlapping ARC stems. We report medical validation accuracy and legal test macro-F1. Differences are in percentage points.

\paragraph{Candidate strategies.}
In the first window we screen blocks on domain questions and forecast science votes from shifts in answer logits (Appendix~\ref{sec:direction}). We fix this choice. In the second window (\emph{Wide}), Random draws 256 examples per format (letters and digits) and sets label quotas for six other strategies. In tie order, these favor correct-label probability closest to $.75$ (Confidence), highest entropy, largest prediction error (single-model EL2N, \citealp{paul2021diet}), least confidence, lowest perplexity (PPL) and similarity to domain examples (RDS, \citealp{xia2024less}). Trials last 32 updates. We evaluate each block after 64 updates (Table~\ref{tab:paired-runs}).

\paragraph{Training orders.}
For each model and domain we use six pairs of orders, giving each run ten eligible donors. We average gains across domains before taking ratios. Pointwise 95\% jackknife intervals omit one pair at a time across domains as both donors and recipients (Appendix~\ref{app:match}).
\subsection{The value of matching strategies to runs}
Most of the pooled gain over Uniform survives exchange (Table~\ref{tab:pilot}). The interval for Moved minus half the Live gain lies above zero on $H$ and joint tests for both models and on original prompts for SmolLM2. Intervals for the matching gain include zero on all four pooled outcomes. SmolLM2's larger gain over Uniform in medicine gives it more weight in the pooled ratio.

\paragraph{Random examples and fixed strategies.}
Uniform draws a \emph{strategy}. Random, one of those strategies, draws \emph{examples}. Live beats Random on the science tests (Table~\ref{tab:fixed}). Confidence scores higher than Live under joint scoring and slightly lower on the original prompts, with both contrasts uncertain. The reversal appears with three formats (Table~\ref{tab:formats}). Live improves Qwen2.5 medical accuracy over Confidence.
\paragraph{Optimal assignments.}
Some exchanges incur large losses. In hindsight, a better assignment is possible on $H$ at the same frequencies. Choosing the best assignment on final $S$ scores adds little over Live on $H$ (Table~\ref{tab:pilot}).
\begin{table}[!t]\centering\footnotesize
\setlength{\tabcolsep}{1pt}
\begin{tabular*}{\columnwidth}{@{\extracolsep{\fill}}llrrr@{}}\toprule
Model & Choice & Local & Moved & Match [95\% CI]\\\midrule
Qwen2.5 & Six & \textbf{.353} & .245 & $.108\,[-.062,.278]$\\
 & Filter & $-.036$ & $\mathbf{-.026}$ & $-.010\,[-.055,.035]$\\
 & Pair only &  $\mathbf{-.012}$ & $-.021$ & $.009\,[-.069,.088]$\\
 & Direct & .692 & \textbf{.780} & $-.089\,[-.247,.069]$\\\midrule
SmolLM2 & Six & \textbf{1.402} & 1.132 & $.270\,[-.069,.609]$\\
 & Filter & .261 & \textbf{.263} & $-.003\,[-.091,.086]$\\
 & Pair only & $.233$ &  $\mathbf{.285}$ & $-.052\,[-.086,-.017]$\\
 & Direct & \textbf{2.580} & 2.319 & $.261\,[-.200,.721]$\\
\bottomrule\end{tabular*}
\caption{\textbf{Restricting the choice of strategy.} Gains on $H$ relative to a uniform draw among eligible strategies. Six excludes EL2N. Filter allows only Confidence and PPL. Both center all seven trials. \emph{Pair only} centers just the two eligible trials. Direct uses all seven without centering.}
\label{tab:menu}
\end{table}
\paragraph{Choosing between strong alternatives.}
Removing EL2N improves the uniform baseline. Both gains shrink but their difference barely changes (Table~\ref{tab:menu}). When only Confidence and PPL can win, the outcome depends on which trials set the average in Equation~\ref{eq:contrast}. Even ineligible trials can move a margin across zero. With just two trials, Moved outperforms local choice on $H$ for SmolLM2. The interval spans zero for Qwen2.5. Table~\ref{tab:extra-rules} compares two other forecasts.
\subsection{From rankings to decisions}
\begin{figure}[t]\centering
\includegraphics[width=\columnwidth]{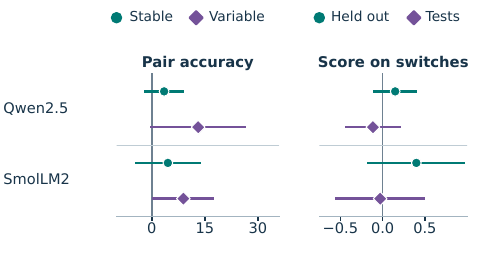}
\caption{\textbf{Ranking strategies and choosing a winner.} Live minus Moved in points, with pointwise 95\% intervals. The panels use separate scales for pairwise ranking accuracy on $H$ (left) and final scores when winners differ (right).}
\label{fig:decisions}
\end{figure}

\paragraph{Ranking accuracy.}
Better rankings can leave the winner unchanged. We exchange full rankings and score the order of each strategy pair on $H$. We call a pair stable if one strategy wins at least $80\%$ of comparisons on final $S$ scores among runs outside the donor's and recipient's groups, counting ties as half. Local rankings help more on variable pairs on average, but the difference is imprecise (Figure~\ref{fig:decisions}, Appendix~\ref{app:ranking}).

\paragraph{When the winners differ.}
Local choices score higher on $H$ on average for both models but lose that edge on joint tests (Figure~\ref{fig:decisions}, right). SmolLM2 always picks Confidence or PPL in medicine. In law it often picks other rules. Exchanges across these groups account for nearly all the estimated matching gain in law (Table~\ref{tab:mix}). Here Live both retains more correct answers and fixes more mistakes on average (Table~\ref{tab:pilot}).
\subsection{Replacing the default training block}
\label{sec:override}
A selector need not choose from a common list of strategies. We test a first-window selector that can keep its best block for the new domain or replace it to protect science performance. We exchange only the decision to switch. Each run supplies both blocks.
\paragraph{Choosing without trial training.}\label{sec:paired}
We use the model's label probabilities to predict how training on a block will shift its preference for each answer label (Shift). Among seven proposals, the default has the best predicted domain score. Its challenger has the most predicted science votes among the rest at warm-up. For both blocks, we update the predicted science votes using the change in answer margins since warm-up. We switch only if the challenger pulls ahead (Appendices~\ref{sec:direction} and~\ref{app:formats}).
\begin{table}[!t]\centering\footnotesize
\setlength{\tabcolsep}{.8pt}
\begin{tabular*}{\columnwidth}{@{\extracolsep{\fill}}llrrr@{}}\toprule
Model & Score & Local & Moved & Match [95\% CI]\\\midrule
Qwen2.5 & $H$ &  $\mathbf{76.676}$ & $76.585$ & $.091\,[-.202,.384]$\\
 & Orig. & $73.609$ &  $\mathbf{73.635}$ & $-.026\,[-.173,.121]$\\
 & Tests &  $\mathbf{52.537}$ & $52.512$ & $.026\,[-.048,.099]$\\
\midrule
Qwen3.5 & $H$ &  $\mathbf{93.985}$ & $93.894$ & $.091\,[-.060,.241]$\\
 & Orig. &  $88.7837$ &  $\mathbf{88.7845}$ & $-.001\,[-.040,.038]$\\
 & Tests &  $\mathbf{80.107}$ & $80.008$ & $.099\,[-.027,.226]$\\
\bottomrule\end{tabular*}
\caption{\textbf{Exchanging the decision to switch.} First-window scores. Moved applies another run's decision to the local alternatives. Intervals omit one prefix index at a time across domains.}
\label{tab:override}
\end{table}

We test both blocks on five prefixes per domain for Qwen2.5 and eight for Qwen3.5-4B \citep{qwen2026qwen35}. We average two minibatch orders per prefix and exchange decisions across prefixes within domains. Both local gains on $H$ are small with intervals spanning zero (Table~\ref{tab:override}).

Matching can help even when a fixed choice does better. In law, switching improves $H$ on average when Qwen3.5 requests it and hurts otherwise. In medicine, switching hurts less when requested, but the default has a higher mean in both groups (Table~\ref{tab:requested}, Appendix~\ref{app:override}).

\subsection{Transfer across training pools}
A rule may work across many training orders because they all draw on the same examples. We train Qwen2.5 on six new medical pools and three existing legal pools, disjoint within each domain. We use two new orders per pool, keep the question split fixed and finish all seven branches. Donors come from other pools in the same domain.
\begin{table}[!t]\centering\footnotesize
\setlength{\tabcolsep}{1pt}
\begin{tabular*}{\columnwidth}{@{\extracolsep{\fill}}lrrrr@{}}\toprule
&\multicolumn{2}{c}{Medicine}&\multicolumn{2}{c}{Law}\\
\cmidrule(lr){2-3}\cmidrule(lr){4-5}
Selector & $H$ & Tests & $H$ & Tests\\\midrule
Uniform & 78.96 & 54.28 & 71.26 & 46.02\\
Confidence & 79.45 & \textbf{57.01} & 73.14 & \textbf{49.07}\\
PPL & 79.33 & 56.67 & \textbf{73.20} & 48.50\\
Coin & 79.39 & 56.84 & 73.17 & 48.79\\
Filter & 79.45 & 56.97 & 73.14 & \textbf{49.07}\\
Pair only & 79.31 & 56.81 & 73.08 & 48.90\\
\midrule
Live & 79.29 & 55.57 & 73.14 & \textbf{49.07}\\
Same pool & \textbf{79.66} & 55.32 & 72.84 & 48.43\\
Cross & 79.47 & 55.68 & 72.95 & 48.42\\
Moved & 79.20 & 55.31 & 73.18 & 48.84\\
Rematched & 79.48 & 55.75 & 72.90 & 48.39\\
\midrule
\multicolumn{5}{@{}l}{\emph{Contrasts by pool [95\% CI]}}\\
Match, $H$ & \multicolumn{2}{r}{$.09\,[-.22,.41]$} & \multicolumn{2}{r}{$-.04\,[-.51,.42]$}\\
Match, Tests & \multicolumn{2}{r}{$.26\,[-.17,.69]$} & \multicolumn{2}{r}{$.23\,[-.09,.54]$}\\
Half, $H$ & \multicolumn{2}{r}{$.07\,[-.58,.72]$} & \multicolumn{2}{r}{$.99\,[-.33,2.30]$}\\
Half, Tests & \multicolumn{2}{r}{$.39\,[-.64,1.42]$} & \multicolumn{2}{r}{$1.30\,[.64,1.96]$}\\
Live $-$ Past & \multicolumn{2}{r}{$-.44\,[-2.50,1.62]$} & \multicolumn{2}{r}{$1.00\,[.56,1.43]$}\\
Moved $-$ Past & \multicolumn{2}{r}{$-.70\,[-2.71,1.31]$} & \multicolumn{2}{r}{$.77\,[.44,1.10]$}\\
\bottomrule\end{tabular*}
\caption{\textbf{Transfer across pools.} Coin mixes Confidence and PPL equally. Same pool and Cross borrow trial effects within and across pools, respectively. Moved copies a winner across pools. Match is Live minus Moved. Half is the Moved gain minus half the Live gain over Uniform. The last rows compare Tests with Past. Intervals omit whole pools.}
\label{tab:pools}
\end{table}

\paragraph{Reusing past choices.}
Past draws strategies at their win frequencies in the original pool. In law, most of Live's gain over Past on joint test accuracy survives exchange across pools (Table~\ref{tab:pools}). Past remains competitive in medicine. All matching intervals span zero.

We fixed Confidence and PPL before testing these pools. Both still adapt to each model by reranking examples.
\paragraph{Sharing trial effects.}
A donor $d$ can share the differences in parentheses in Equation~\ref{eq:contrast} instead of its winner. Each recipient $r$ adds them to its own margins $m^r$, so recipients can choose different strategies. Let $T_d$ contain the $m$ runs in other pools of the same domain and $j_{rd}$ denote $r$'s choice with $d$'s trials. The mean scores are
\begin{align}
 M_d &= m^{-1}\sum_{r\in T_d}g_{rj_d},\nonumber\\
 C_d &= m^{-1}\sum_{r\in T_d}g_{rj_{rd}},\nonumber\\
 R_d &= m^{-2}\sum_{r,s\in T_d}g_{rj_{sd}}.\label{eq:cross}
\end{align}
Moved ($M_d$) copies the winner. Cross ($C_d$) shares trial effects. Rematched ($R_d$) averages over all permutations of the Cross choices among recipients, including fixed points. Thus
\begin{equation}
 C_d-M_d=(C_d-R_d)+(R_d-M_d).
 \label{eq:crossdiff}
\end{equation}
The first term measures how well Cross matches choices to recipients. The second captures the change in strategy frequencies. If every recipient switches to the same rule, $C_d=R_d$ and the entire difference comes from frequency. We average over donors.
On medical $H$, sharing trial effects improves on copying winners on average. In law the order reverses. In both domains, permuting the new choices barely changes the mean. The observed difference comes mainly from changes in strategy frequencies (Table~\ref{tab:decompose}).
\begin{figure}[t]\centering
\includegraphics[width=\columnwidth]{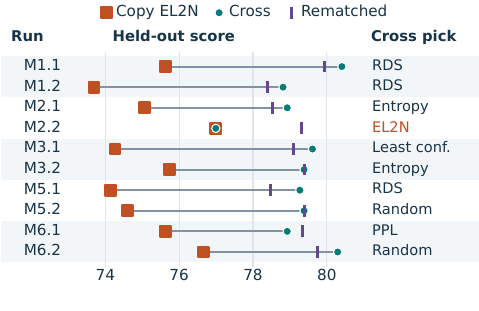}
\caption{\textbf{One donor, ten recipients.} Copying the winner from the first run of medical pool 4 (M4.1) gives every recipient EL2N. Cross shares trial effects. Ticks show expected scores after permuting the Cross choices among recipients.}
\label{fig:pool}
\end{figure}
\begin{table}[t]\centering\footnotesize
\setlength{\tabcolsep}{1pt}
\begin{tabular*}{\columnwidth}{@{\extracolsep{\fill}}llrrr@{}}\toprule
Domain & Outcome & Total & Frequency & Match\\\midrule
Medicine & $H$ & $+.274$ & $+.287$ & $-.013$\\
& $H$ w/o M4 & $-.100$ & $-.076$ & $-.024$\\
& $H$, two & $+.024$ & $+.009$ & $+.015$\\
& Tests & $+.365$ & $+.438$ & $-.073$\\\midrule
Law & $H$ & $-.233$ & $-.281$ & $+.049$\\
& $H$, two & $+.028$ & $+.005$ & $+.024$\\
& Tests & $-.420$ & $-.457$ & $+.037$\\
\bottomrule\end{tabular*}
\caption{\textbf{Sharing trial effects versus copying winners.} Columns give $C-M$, $R-M$ and $C-R$ averaged over donors (Equation~\ref{eq:crossdiff}). Rows marked \emph{two} restrict the choice to Confidence and PPL after centering all trials. On medical $H$, the 95\% intervals for frequency and matching are $[-.685,1.259]$ and $[-.127,.101]$.}
\label{tab:decompose}
\end{table}

\paragraph{Case study.}
In the first run of medical pool 4 (M4.1), EL2N narrowly beats Confidence in the trial vote but finishes last on $H$. Copying this winner spreads the error to every other pool. Sharing trial effects usually avoids it (Figure~\ref{fig:pool}). Dropping M4 as both donor and recipient reverses the mean advantage. In law, donors choose only Confidence and PPL, so sharing predictions can introduce weaker alternatives.
\subsection{Trial length and candidate overlap}
\begin{table}[!t]\centering\footnotesize
\setlength{\tabcolsep}{1.2pt}
\begin{tabular*}{\columnwidth}{@{\extracolsep{\fill}}l*{6}{r}@{}}\toprule
&\multicolumn{2}{c}{Q tight}&\multicolumn{2}{c}{Q wide}&\multicolumn{2}{c}{S wide}\\
\cmidrule(lr){2-3}\cmidrule(lr){4-5}\cmidrule(lr){6-7}
Forecast & Dir. & $H$ & Dir. & $H$ & Dir. & $H$\\\midrule
Shift & 48.3 & \textbf{.07}& 45.6 & .07& 42.6 & $-4.00$\\
Live, 8 & \textbf{53.6}& $-.05$& 51.8 & .25 & 67.4 & 2.26\\
Live, 32 & 46.5 & .03 & \textbf{75.3} & .72& \textbf{80.7} & \textbf{2.63}\\
Reuse, 32 & 52.7 & .02 & 74.9 & .80& 71.6 & 2.21\\\midrule
PPL & --- & .03 & --- & \textbf{.83} & --- & 2.02\\
\bottomrule\end{tabular*}
\caption{\textbf{Trial length and ranking accuracy.} Q and S denote Qwen2.5 and SmolLM2. Dir. measures how often the forecast orders unequal final $S$ scores correctly, with half credit for ties. $H$ gives gains over uniform choice. Reuse borrows trials from the paired run.}
\label{tab:transfer}
\end{table}

We compare Shift with trials of 8 and 32 updates. Longer trials improve ranking most when strategies can choose different examples (Table~\ref{tab:transfer}). In Wide, Qwen2.5 ranks pairs about as accurately with a partner's trials as with its own, while SmolLM2 benefits from local trials. In \emph{Tight}, Qwen2.5 strategies share 224 examples per format and select only 32 of the next 64. The longer trial then gives about the same small mean gain on $H$ as fixed PPL.

A similar pattern appears in continuous training with label shifts. Refreshing predictions often changes the winning block but replaces few examples. Freezing predictions at warm-up preserves most of the science gain over random sampling (Tables~\ref{tab:primary}, \ref{tab:refresh} and~\ref{tab:matched}).
\subsection{How one choice affects the next}
\label{sec:double}
Our main comparison holds the first choice fixed. To trace its effect on the second, we run seven short trials at \emph{both} windows. In each of four medical pools, two Qwen2.5 runs keep or swap their first winners. We train on the assigned blocks and rebuild the candidates from each updated model. The two runs then keep or swap their new winners.
\begin{table}[!t]\centering\footnotesize
\setlength{\tabcolsep}{1pt}
\begin{tabular*}{\columnwidth}{@{\extracolsep{\fill}}llrrrr@{}}\toprule
First & Second & $S$ & $H$ & Tests & Medical\\\midrule
Keep & Keep & 79.34 & 79.64 & 55.06 & \textbf{47.02}\\
Keep & Swap & 79.19 & 79.56 & 54.92 & 46.81\\
Swap & Keep & \textbf{79.54} & 79.66 & 55.62 & 46.73\\
Swap & Swap & 79.31 & \textbf{79.76} & \textbf{55.64} & 46.66\\
\bottomrule\end{tabular*}
\par\smallskip
\begin{tabular*}{\columnwidth}{@{\extracolsep{\fill}}lrrr@{}}
 & $H$ & Tests & Medical\\\midrule
$I$ & $.19\,[-.29,.66]$ & $.17\,[-.31,.65]$ & $.14\,[-.02,.30]$\\
\bottomrule\end{tabular*}
\caption{\textbf{Exchanging decisions twice.} $I$ is the effect of keeping the second choice after keeping the first, minus its effect after exchanging the first. Intervals are over four medical pools.}
\label{tab:double}
\end{table}

Swapping the first winners changes which strategy wins next in half the runs. In one pool both runs then favor Confidence, so the second swap has no effect.

Keeping both choices gives higher medical accuracy than swapping both. The science scores favor swapping on average, with intervals spanning zero. Keeping the second choice after a local first choice improves medical accuracy in every pool. The interaction intervals include zero for all three outcomes (Table~\ref{tab:double}, Appendix~\ref{app:sequence}).
\subsection{The cost of measuring adaptation}
\begin{table}[t]\centering\footnotesize
\setlength{\tabcolsep}{1.5pt}
\begin{tabular*}{\columnwidth}{@{\extracolsep{\fill}}lrrrrrr@{}}\toprule
&&&\multicolumn{2}{c}{$H$}&\multicolumn{2}{c}{Tests}\\
\cmidrule(lr){4-5}\cmidrule(lr){6-7}
Model & $k$ & Extra & Ind. & Bal. & Ind. & Bal.\\\midrule
Qwen2.5 & 1 & .725 & .107 & \textbf{.088} & .200 & \textbf{.103}\\
 & 2 & 1.255 & .071 & \textbf{.058} & .133 & \textbf{.069}\\
 & 4 & 1.956 & .043 & \textbf{.036} & .082 & \textbf{.042}\\
SmolLM2 & 1 & .658 & .138 & \textbf{.113} & .216 & \textbf{.060}\\
 & 2 & 1.109 & .092 & \textbf{.076} & .144 & \textbf{.040}\\
 & 4 & 1.687 & .056 & \textbf{.046} & .088 & \textbf{.025}\\
\bottomrule\end{tabular*}
\par\smallskip
\begin{tabular*}{\columnwidth}{@{\extracolsep{\fill}}lrrrrr@{}}\toprule
& & \multicolumn{2}{c}{$H$}&\multicolumn{2}{c}{Tests}\\
Model & Extra & RMSE & $>0$ & RMSE & $>0$\\\midrule
Qwen2.5 & 1.479 & .107 & 4866 & .159 & 4900\\
SmolLM2 & 1.421 & .223 & 4900 & .216 & 4900\\
\bottomrule\end{tabular*}
\caption{\textbf{Sampling error at equal expected cost.} Extra counts additional branches per run on average. The top panel gives the RMSE of the matching estimate for $k$ draws without replacement, independent across targets (Ind.) or balanced (Bal.). The bottom adds a uniform draw to one exchange and reports RMSE for Moved minus half the Live gain, with positive estimates out of 4,900 draws.}
\label{tab:budget}
\end{table}
\paragraph{Estimating the matching gain.}
After local trials, an exchange needs at most one extra branch per run. If donor and recipient choose the same strategy, the local branch supplies both scores. We use all completed branches to compute the exact matching gain, then measure how closely a sample of exchanges estimates it (Table~\ref{tab:budget}).

Independent draws can overrepresent a weak strategy. Balancing fixes the counts and cancels any advantage common to all runs (Proposition~\ref{prop:match}). At equal expected cost it reduces sampling error on joint test accuracy for both models. For SmolLM2 on $H$, its advantage depends on pair order.

For SmolLM2 on the joint tests, a single draw often gets the sign of the small matching gain wrong. Repeating the exchange lets us estimate the sampling variance (Appendix~\ref{app:precision}).

\paragraph{The uniform baseline.}
Testing whether more than half the gain survives also requires a Uniform score. One random offset per domain supplies a uniform draw for each run. We reuse completed blocks (Appendix~\ref{app:match}). For the trained models, more than half the gain survives in nearly every draw on $H$ and every draw on the joint tests.

\paragraph{Sharing predictions.}
In both domains, sharing trial predictions across four runs offsets the donor's training cost in A100 time (Appendix~\ref{app:sharing}). Confidence is faster than Live on these pools and scores at least as well on joint tests. Live scores higher on medical questions (Table~\ref{tab:practice}).

\section{Conclusion}
A selector can perform well by favoring strategies that work across runs. We measured the value of matching strategies to runs by exchanging final choices at fixed frequencies while each model ranked its own examples. Most of the pooled gain on held-out science questions survived, though the share varied by domain. Earlier choices also changed which strategy the model preferred next. After short trials, a balanced exchange estimates the matching gain without bias using at most one extra training branch per run.
\label{sec:conclusion-end}

\section*{Limitations}
We study two rounds of selection for English multiple-choice tasks. Our main comparison fixes the first choice and exchanges the second. The questions in $H$ were available during method development and held out from both decisions in this comparison.

\section*{Ethical Considerations}
We evaluate medical and legal reasoning on multiple-choice benchmarks. Court opinions can identify individuals, so the accompanying materials omit case text.

\section*{Acknowledgments}
LLM was used for language polishing. All AI-assisted parts were reviewed and verified by the authors, who take full responsibility for the content of this paper.

\bibliography{references}
\clearpage
\appendix
\input{appendix}
\end{document}

%% file: appendix.tex
\section{Proofs and Local Guarantees}
\subsection{Matching strategies to runs}\label{app:match}
\paragraph{Proof of Proposition~\ref{prop:match}.}
There are $L=N-2$ eligible donors per run and equally many plans. Subtracting $h$ modulo $P$ and applying the same flip inverts $\pi_{ht}$, so each plan uses every donor once. For target $(b,i)$ and eligible donor $(a,j)$, exactly one plan connects them, with $h=(a-b)\bmod P$ and $t=i\oplus j$. Fix the trained outcomes and write $x_{rs}=g_{rj_r}-g_{rj_s}$. If $Z_\ell$ is the mean difference under plan $\ell$, then
\begin{align*}
 \E\widehat M
 &=\frac1L\sum_{\ell=1}^L Z_\ell
 =\frac1{NL}\sum_r\sum_{s\in \mathcal{D}_r}x_{rs}\\
 &=\frac1N\sum_r(g_{rj_r}-c_r)=M.
\end{align*}
Under additivity, $\alpha_r$ cancels within each run. Since every winner appears once, $\sum_r\beta_{j_r}=\sum_r\beta_{j_{\pi(r)}}$ and each plan returns zero. For a uniform eligible ordered pair, $(r,s)$ and $(s,r)$ have the same probability. Hence
\begin{align*}
 M&=\E_{r,s}x_{rs}=\tfrac12\E_{r,s}(x_{rs}+x_{sr})\\
  &=\tfrac12\E_{r,s}[(g_{rj_r}-g_{rj_s})-(g_{sj_r}-g_{sj_s})].
\end{align*}
Thus even when two runs rank the strategies alike, the size of the advantage can differ.

\paragraph{Relation to random allocation.}
Within one domain let $A_{ri}=\boldsymbol 1\{j_r=i\}$ and $p_i=N^{-1}\sum_r A_{ri}$. An unrestricted random permutation assigns strategy $i$ to each run with probability $p_i$. The gain over this allocation is
\begin{align*}
 M_{\rm all}&=\frac1N\sum_{r,i}(A_{ri}-p_i)g_{ri}\\
 &=\sum_i\operatorname{Cov}_N(A_{\cdot i},g_{\cdot i}),
\end{align*}
where the covariance uses divisor $N$. This is the empirical analogue of comparing treatment rules at a fixed rate \citep{imai2023experimental}. Here each strategy selects the recipient's own examples. Let $r'$ denote the partner of $r$ and $M_{\rm pair}=N^{-1}\sum_r x_{rr'}$. The unrestricted average includes the $N-2$ eligible donors, the partner and the target itself, for which $x_{rr}=0$. Hence
\[
 M_{\rm all}=\frac{N-2}{N}M+\frac1N M_{\rm pair}.
\]
The All donors column in Table~\ref{tab:pilot} uses this unrestricted allocation.

\paragraph{Sampling several plans.}
Let $J_\ell$ indicate whether plan $\ell$ appears in a uniform sample of $k$ distinct plans. Then $\E J_\ell=k/L$ and $\E[J_\ell J_a]=k(k-1)/(L(L-1))$ for $a\ne\ell$. Centering gives $z_\ell=Z_\ell-M$ with $\sum_\ell z_\ell=0$. Squaring this sum yields $\sum_{\ell\ne a}z_\ell z_a=-\sum_\ell z_\ell^2$ over ordered pairs. Thus
\begin{align*}
 \widehat M_k&=k^{-1}\sum_\ell J_\ell Z_\ell,\qquad \E\widehat M_k=M,\\
 \operatorname{Var}(\widehat M_k)&=k^{-2}\E\big(\textstyle\sum_\ell J_\ell z_\ell\big)^2\\
 &=\frac{1}{k^2}\left(\frac{k}{L}-\frac{k(k-1)}{L(L-1)}\right)\sum_\ell z_\ell^2\\
 &=\frac{1-k/L}{k}\frac{\sum_\ell z_\ell^2}{L-1}.
\end{align*}
For independent draws across targets, we apply the same calculation to each target's $L$ differences $x_{rs}$, add the variances and divide by $N^2$. In both designs we sample independently across domains. The variance of their mean is therefore one quarter of the sum of their variances.

Under either design, each target receives a uniform sample of $k$ distinct donors. Suppose $n_{ri}$ of the $L$ eligible donors choose strategy $i$. The expected number of additional branches for $r$ is
\[
 \sum_{i\ne j_r}\left(1-\frac{\binom{L-n_{ri}}{k}}{\binom Lk}\right).
\]
The fraction is the probability of missing strategy $i$ entirely. Repeated assignments reuse the same trained branch. Table~\ref{tab:budget} holds the order of the pairs fixed. To measure the effect of pair order, we permute pairs and randomly flip positions within each pair, independently by domain. Balancing yields lower error than independent draws on Tests in all 1,000 permutations. On $H$ it yields lower error in 992 permutations for Qwen2.5 and 415 for SmolLM2.

For $k>1$ we can estimate sampling variance directly. Let $\bar Z$ be the sample mean and $s^2=\sum_{J_\ell=1}(Z_\ell-\bar Z)^2/(k-1)$. The identity
\[
 s^2=\frac{\sum_{\ell<a}J_\ell J_a(Z_\ell-Z_a)^2}{k(k-1)}
\]
and the joint inclusion probability give $\E s^2=\sum_\ell z_\ell^2/(L-1)$. Thus $(1-k/L)s^2/k$ estimates the variance of the sample mean conditional on the trained outcomes.

\paragraph{Retention of more than half the gain.}
Let $G=N^{-1}\sum_r g_{rj_r}$, $C=N^{-1}\sum_r c_r$ and $U=N^{-1}\sum_r u_r$. Index strategies from zero. In each domain draw $a$ uniformly from $\{0,\ldots,K-1\}$ independently of the exchange. The extra comparison gives
\begin{align*}
 \widehat U&=N^{-1}\sum_r g_{r,(r+a)\bmod K},\\
 \E\widehat U&=\frac1{NK}\sum_r\sum_{i=0}^{K-1} g_{ri}=U.
\end{align*}
Since $M=G-C$, the contrast is
\begin{align*}
 D&=(C-U)-\tfrac12(G-U)\\
  &=\tfrac12(G-U)-M,\\
 \widehat D&=\tfrac12(G-\widehat U)-\widehat M,\\
 \E\widehat D&=D,\\
 \mathrm{Var}(\widehat D)&=\tfrac14\mathrm{Var}(\widehat U)+\mathrm{Var}(\widehat M).
\end{align*}
Independence conditional on the trained outcomes gives the last line. When $G>U$, a positive $D$ means the exchange retains more than half the gain. If we have already trained $c$ distinct strategies in a run, the uniform draw requires a new branch with probability $1-c/K$. For one balanced exchange with $e$ expected extra branches, the combined cost is therefore $e+1-(1+e)/K$ extra branches per run. We enumerate plans and offsets independently in each domain and average the estimates. The $[K(2P-2)]^2$ draws measure sampling error for fixed training outcomes.

\paragraph{Equal scores across assignments.}
All permutations of the observed winners have the same mean if and only if scores are additive on winning strategies. The cancellation argument above proves sufficiency.

For necessity, fix a run $t$ and a winning strategy $k$. Assign any other winner $i$ to run $r\ne t$ and $k$ to $t$. Keep all remaining assignments fixed. Swapping $i$ and $k$ must preserve the total, so
\begin{align*}
 g_{ri}+g_{tk}&=g_{rk}+g_{ti},\\
 g_{ri}&=\underbrace{g_{rk}}_{\alpha_r}+\underbrace{(g_{ti}-g_{tk})}_{\beta_i}.
\end{align*}
The identity also holds for $i=k$ or $r=t$. To solve Equation~\ref{eq:ceiling}, give edge $(r,s)$ weight $g_{rj_s}$. A perfect matching uses every donor once. Conversely, we can realize any assignment with the observed counts by matching recipients to donors of the same strategy. We solve this problem separately in each domain. For Fit on $S$, we also average over ties. With remaining counts $a$ at run $r$, the recursion is
\[
 V_r(a)=\max_{i:a_i>0}\{g^S_{ri}+V_{r+1}(a-e_i)\}
\]
with $V_{N+1}(0)=0$. We weight each maximizing branch by its number of optimal completions, treating sums within $10^{-9}$ as ties. We then use these probabilities to average scores on $H$ and the tests.

\paragraph{Uncertainty.}
For each group $b$, we omit its runs as both targets and donors and recompute the contrast $x_b$. With $B$ groups and $\bar x=B^{-1}\sum_b x_b$, the interval extends on either side of the full estimate by
\[
 t_{B-1,.975}\sqrt{\tfrac{B-1}B\textstyle\sum_b(x_b-\bar x)^2}.
\]
The jackknife groups are order pairs across domains in Table~\ref{tab:pilot} and pools within a domain in Table~\ref{tab:pools}. The approximate intervals for law in the latter table use three pools.
\subsection{Screened proposals and feedback}
\label{sec:direction}
For the first choice in Wide, the binary decision and continuous training, we approximate how a block shifts the model's preference for each answer symbol. Let $p$ be the distribution at the first distinguishing token, $y$ the correct symbol and $r=e_y-p$. Within each format and label, we rank examples by
\begin{equation}
 -4(p_y-c)^2+u^\top r,\quad u\in\{0,\pm e_1,\ldots,\pm e_K\},
 \label{eq:tilt}
\end{equation}
where $K$ here counts labels and $c=.75$. For block $D$ in window $W$, the shift within a format is $b_D=8(\bar r_D-\bar r_W)$. Adding the correct-minus-rival shift to the warm-up margins gives $M_i$ for block $i$. Reordered options use letter shifts. The Warm baseline uses $M_i$ directly. We update this forecast by adding the observed change $e$ in reference margins since warm-up before applying Equation~\ref{eq:vote}. Ties favor the higher domain score, then the earlier proposal.

For the first choice in Wide, Bounded clips the update for question $z$ to $e_z/\max(1,\|e_z\|_\infty/\kappa)$ with $\kappa=\log 1.25$. This cap lets Cover certify the winner before reading all questions (Appendix~\ref{app:cover}). The Soft variant uses the full update and replaces the indicator with $\sigma(\min_f(M_{izf}+e_{zf})/\kappa)$. Soft warm sets $e=0$.

For the label-shift comparison in Table~\ref{tab:refresh}, let $p^r$ and $a^r$ denote the changes since warm-up after the prefix and the first selected block, respectively. Prefix uses $p^r$ and Live uses $a^r$. Given a partner $s$, Other takes its entire update $a^s$ while Increment adds just the latest change $a^s-p^s$ to $p^r$. In continuous training, \method{} applies Bounded and Cover twice. Live and Borrow clip only the first update in the two-window label-shift comparison. We use unclipped margins for trial forecasts.
\subsection{Prediction errors and the winning block}
Write $v_{iz}$ for the binary vote after training on block $i$. A question is a \emph{split} ($I_z=1$) if the trained models differ in correctness and an \emph{agreement} ($I_z=0$) otherwise. Models can agree while giving different wrong answers. For forecast $a$ with votes $Y^a_{iz}$, define $d^a_{ijz}=w_z(Y^a_{iz}-Y^a_{jz})$. Suppressing $i,j$, the predicted lead is
\begin{equation}
 \underbrace{\sum_{I_z=0}d^a_z}_{A^a_{ij}}+
 \underbrace{\sum_{I_z=1}d^a_z}_{B^a_{ij}}.
 \label{eq:decomp}
\end{equation}
Only splits contribute to the measured lead $D_{ij}=\sum_z w_z(v_{iz}-v_{jz})$. The term $A^a_{ij}$ is therefore spurious. If $D_{ij}>0$, correcting every split still leaves $i$ strictly below $j$ exactly when $A^a_{ij}<-D_{ij}$.

After training all candidates, we can separate the two sources of error by varying the terms independently. On agreements we use forecast $P$, forecast $Q$ or equal votes. On splits we use $P$, $Q$ or the observed votes. Keeping $P$ on agreements while correcting all splits, for example, gives $A^P_{ij}+D_{ij}$.

\subsection{The value of overriding a default}
\label{app:override}
Consider a model that can accept a proposed training block or replace it. For $N>1$ prefixes in one domain, write $a_r=1$ for replacement and $a_r=0$ for acceptance. Let $d_r=g_{r1}-g_{r0}$ denote the measured benefit of replacement for prefix $r$. The replacement blocks can differ across prefixes. Write $p=N^{-1}\sum_r a_r$. For a uniformly chosen other prefix $s$,
\begin{align*}
q_r&=\Pr(a_s=1\mid r)=\frac{Np-a_r}{N-1},\\
g_{r,a_r}&=g_{r0}+a_rd_r,\\
\E_s[g_{r,a_s}\mid r]&=g_{r0}+q_rd_r.
\end{align*}
Subtracting and averaging over prefixes gives
\begin{align*}
M&=\frac1N\sum_r(a_r-q_r)d_r\\
 &=\frac1{N-1}\sum_r(a_r-p)d_r\\
 &=\frac{(1-p)\sum_{a_r=1}d_r-p\sum_{a_r=0}d_r}{N-1}.
\end{align*}
If both actions occur, substitute the group means $\bar d_1$ and $\bar d_0$ to obtain
\begin{align*}
 M&=\frac{(1-p)Np\bar d_1-pN(1-p)\bar d_0}{N-1}\\
  &=\frac{N}{N-1}p(1-p)(\bar d_1-\bar d_0).
\end{align*}
Thus matching helps exactly when replacement has a larger mean benefit in runs that request it. If every run makes the same choice, $a_r=q_r$ and $M=0$. These prefixes have no designated partners. A common uniform shift of $1$ to $N-1$ positions modulo $N$ uses each action once and assigns every eligible donor with probability $1/(N-1)$.
\subsection{Certifying a forecast winner}
\label{app:cover}
For each unread question we allow an independent shift in $E=(-R,R)^F$ on $F$ valid coordinates. We take $R=\kappa+10^{-8}$ to include the clipping boundary. Write $d_{jhz}=Y_{jz}-Y_{hz}$ and $b_{jhz}=\max_{e\in E}d_{jhz}(e)$. After reading $\mathcal A$, the largest possible lead of $j$ over $h$ is
\begin{equation}
 H_{jh}=\sum_{z\in\mathcal A}w_z d_{jhz}+\sum_{z\notin\mathcal A}w_z b_{jhz}.
 \label{eq:lead}
\end{equation}
Suppress $z$. Block $i$ passes on $B_i=\{e\in E:e_f>-M_{if}\ \forall f\}$. This set is nonempty exactly when $\min_f M_{if}>-R$ and equals $E$ exactly when $\min_f M_{if}\ge R$. A lead of one requires a point in $B_j\setminus B_h$, which exists if and only if
\[
 \min_f M_{jf}>-R,\quad
 \exists f:\ M_{hf}<\min(M_{jf},R).
\]
On this coordinate we can exceed $-M_{jf}$ while staying at or below $-M_{hf}$. The others can approach $R$. The maximum is $-1$ when $B_j$ is empty and $B_h=E$, and zero in all remaining cases.

Index blocks in tie order and set $\tau_{jh}=\boldsymbol1\{j<h\}$. With integer weights, $h$ can win exactly when $H_{hj}\ge\tau_{jh}$ for every rival $j$. To attain the bounds together, let $h$ pass each unread question whenever feasible. Subject to this condition, choose a shift for each rival that makes it fail whenever possible. Taking the coordinatewise minimum preserves each failure and keeps $h$ passing wherever feasible. Finally, $h$ wins every completion exactly when $H_{jh}+\tau_{jh}\le0$ for all rivals.

\paragraph{Cover.}
Let $h$ lead when unread shifts are zero. For each potential challenger $j$, initialize the demand $q'_j=[H_{jh}+\tau_{jh}]_+$. Choose the unread question maximizing
\[
 \sum_j\min\{q'_j,w_z[b_{jhz}-d_{jhz}(0)]\}
\]
and reduce each demand by its summand. Ties follow question order. The credits suffice because $h$ wins at zero. For fixed groups we sum credits before capping them and rank by credit per item. We query when the batch fills or all demands vanish, then recompute the bounds. We stop when only one winner remains possible or return the provisional leader at the query limit.

\section{Training and evaluation}
\label{app:protocol}
\paragraph{Optimization.} We train rank-four LoRA adapters on query and value projections with scale 8 and AdamW \citep{loshchilov2019adamw} ($.9,.999$, $\varepsilon=10^{-8}$). We use no weight decay, clipping or dropout. Loss averages over answer tokens and then examples (3,072-token limit). Medical warm-up takes 64 steps at $2\times10^{-4}$. Frozen weights use BF16. In paired trials and continuous runs, adapters and optimizer states use FP32 except for BF16 warm-up in continuous Qwen2.5 training.

\paragraph{Evaluation.} We score MedMCQA validation (4,183) and the full CaseHOLD (5,314), ARC (1,172) and OBQA (500) tests. We remove a CaseHOLD test duplicate from development.

\paragraph{Effect of overlapping ARC stems.}\label{app:overlapbound}
With training and selection fixed, let $a$ and $b$ denote ARC accuracy on the retained and excluded items, respectively. For $q=9/1172$, full accuracy is $(1-q)a+qb$. Removing the nine items changes each Tests score by at most $q|a-b|/2\le50q$ points. For raw Moved, Live and Uniform scores $C,L,U$,
\[
 |\Delta(C-(L+U)/2)|\le 100q < .768 .
\]
For both models, the estimated contrast on Tests and $L-U$ exceed this bound (Table~\ref{tab:pilot}). Both remain positive after exclusion. The bound applies to point estimates and allows either sign for $L-C$.

\subsection{Constructing training blocks}

We chose the schedule, prompts, window size, $c=.75$ and $\kappa=\log 1.25$ using ARC development data and 1,024 medical or 1,536 legal development items. The 512 warm-up examples, medical candidates, references and development items come from MedMCQA training. These sets and validation are disjoint by ID and normalized stem.

\paragraph{Training schedule.}
After warm-up, each batch contains eight examples. The prefix uses 512 steps on 4,096 letter prompts at $1.2\times10^{-4}$. We retain the adapter and optimizer state. Each block contains 256 digit prompts and 256 letter prompts. Each selected block adds 64 steps at $4\times10^{-5}$, giving 640 steps on 5,120 examples. Full passes take 1,024 steps at these rates or a constant $3\times10^{-5}$. We sort by length in groups of up to 1,024 and shuffle batches.

\paragraph{Optimal ranking within labels.}
For each format, let $p_i$ be the softmax over labels at the first distinguishing token. For logit $l_j$, $\partial\log p_{iy_i}/\partial l_j=\boldsymbol1\{j=y_i\}-\exp(l_j)/\sum_k\exp(l_k)$, so the gradient is $r_i=e_{y_i}-p_i$. A step of size $\alpha=8$ on mean log probability shifts the biases by $b_D=\alpha(\bar r_D-\bar r_W)$ for subset $D$ relative to window $W$. For direction $u$ we maximize
\[
 -\frac{4}{|D|}\sum_{i\in D}(p_{i y_i}-c)^2+u^\top b_D/\alpha.
\]
Substituting $b_D$ gives the mean score in Equation~\ref{eq:tilt} minus the constant $u^\top\bar r_W$. Any higher-scoring replacement within a label improves the objective, so ranking within labels is optimal under the quotas. Shifts follow displayed symbols and vanish for unseen labels.

\paragraph{Domain screen.}
We keep letter subsets within half a point of the best predicted accuracy or macro-F1 on 768 domain references and pair each with every digit subset. Ties favor higher domain scores, then earlier letter and digit proposals. Votes require positive first-token margins. For benchmark evaluation we score the full reply including the end token and break ties by original option order.

\subsection{Controls and paired comparisons}
\begin{table*}[t]\centering\footnotesize
\setlength{\tabcolsep}{1.5pt}
\begin{tabular*}{\textwidth}{@{\extracolsep{\fill}}lrrrrrrrrrrr@{}}\toprule
& &\multicolumn{5}{c}{Medicine}&\multicolumn{5}{c}{Law}\\
\cmidrule(lr){3-7}\cmidrule(lr){8-12}
&& &\multicolumn{2}{c}{ARC}&\multicolumn{2}{c}{OBQA}&&\multicolumn{2}{c}{ARC}&\multicolumn{2}{c}{OBQA}\\
\cmidrule(lr){4-5}\cmidrule(lr){6-7}\cmidrule(lr){9-10}\cmidrule(lr){11-12}
Training data & Steps & Acc. & Orig. & Joint & Orig. & Joint & F1 & Orig. & Joint & Orig. & Joint\\\midrule
After warm-up & 0 & 44.63 & 73.98 & 50.34 & 70.20 & 36.80 & 51.33 & 73.98 & 50.34 & 70.20 & 36.80\\
After random prefix & 512 & 46.72 & 75.77 & 56.57 & 73.52 & 47.08 & 73.34 & 71.30 & 49.90 & 71.88 & 40.16\\
\midrule
Full pool, constant & 1024 & 46.28 & 75.55 & 53.91 & 72.40 & 41.96 & 70.84 & \textbf{72.46} & 47.78 & 71.20 & 37.56\\
Full pool, two-stage & 1024 & \textbf{47.32} & \textbf{75.78} & \textbf{58.75} & \textbf{73.96} & \textbf{49.40} & \textbf{74.75} & 70.51 & \textbf{49.01} & \textbf{72.44} & \textbf{42.80}\\
\midrule
Pool prefix & 640 & 45.92 & 74.95 & 53.12 & 72.44 & 41.80 & 69.22 & \textbf{73.23} & 49.83 & 70.16 & 38.28\\
Random, mixed & 640 & \textbf{47.25} & 75.75 & 58.02 & 73.52 & 47.76 & 73.63 & 71.26 & 50.38 & 72.28 & 42.60\\
Low perplexity & 640 & 46.10 & 76.55 & 59.47 & 74.00 & \textbf{53.48} & 73.38 & 71.71 & 52.80 & \textbf{72.48} & 45.68\\
RDS & 640 & 47.00 & 75.78 & 57.88 & 73.68 & 48.80 & \textbf{73.70} & 71.31 & 50.68 & 72.12 & 43.32\\
LESS-1C & 640 & 46.11 & 76.52 & \textbf{59.68} & 73.84 & \textbf{53.48} & 73.36 & 71.64 & \textbf{53.53} & 72.24 & 46.44\\
UDS & 640 & 47.18 & 75.78 & 57.83 & 73.52 & 47.96 & 73.65 & 71.25 & 50.55 & 71.64 & 42.88\\
Confidence & 640 & 46.06 & 76.69 & 59.54 & 73.80 & 53.36 & 73.27 & 71.59 & 53.40 & 72.12 & 46.12\\
Domain screen & 640 & 46.18 & 76.74 & 59.30 & \textbf{74.24} & 53.44 & 73.56 & 71.59 & 53.34 & 72.20 & 46.40\\
Warm feedback & 640 & 46.32 & 76.60 & 59.47 & 74.04 & 53.04 & 73.38 & 71.60 & 53.48 & 72.28 & \textbf{46.60}\\
\method{} & 640 & 46.16 & \textbf{76.76} & 59.39 & 74.08 & 53.08 & 73.46 & 71.60 & 53.50 & 72.36 & 46.44\\
\bottomrule\end{tabular*}
\caption{\textbf{Continuous training on Qwen2.5.} We average over five training orders. Orig. scores the original prompt and Joint requires success in all five formats. Pool prefix stops the constant-rate run at 640 steps. Subsequent rows share a random prefix. Warm feedback freezes only the science margins, which \method{} updates with Bounded and Cover. Bold marks the best scores for each step count.}
\label{tab:primary}
\end{table*}
\begin{table}[!t]\centering\footnotesize
\setlength{\tabcolsep}{.65pt}
\begin{tabular*}{\columnwidth}{@{\extracolsep{\fill}}llrrrr@{}}\toprule
Model & vs. & Swap & New & $\Delta S$ & $\Delta H$ [95\% CI]\\\midrule
\multicolumn{6}{@{}l}{\emph{Last decision, fixed candidates}}\\
Qwen2.5 & Other & 21/24 & 6.3\% & $.16$ & $-.09\, [-.39,.20]$\\
 & Incr. & 14/16 & 4.2\% & $.21$ & $-.07\, [-.31,.17]$\\
 & Rebatch & 2/16 & 0.4\% & $.02$ & $.01\, [-.03,.06]$\\
\midrule
SmolLM2 & Other & 18/24 & 5.2\% & $.10$ & $.05\, [-.17,.27]$\\
 & Incr. & 15/16 & 5.6\% & $.03$ & $.12\, [-.33,.58]$\\
 & Rebatch & 1/16 & 0.1\% & $.08$ & $.02\, [-.04,.08]$\\
\midrule
\multicolumn{6}{@{}l}{\emph{Both decisions, Live vs.\ Borrow}}\\
Qwen2.5 & Med. & 7/8 & 2.9\% & $.09$ & $-.01\,[-.37,.34]$\\
 & Law & 8/8 & 6.3\% & $-.03$ & $-.20\,[-.73,.33]$\\
 & Pooled & 15/16 & 4.6\% & $.03$ & $-.11\,[-.35,.14]$\\
\bottomrule\end{tabular*}
\caption{\textbf{Feedback sources and inference batches.} Swap counts runs that change at least one block. New is the fraction of examples replaced. Differences subtract each alternative from Live. Intervals use reciprocal pairs (top) or target orders (bottom).}
\label{tab:refresh}
\end{table}
In continuous training, \method{} uses Bounded at both windows and stops when Cover certifies the winner (Tables~\ref{tab:primary} and~\ref{tab:transfer_controls}). In Table~\ref{tab:refresh} we reserve $H$ for evaluation. Rebatch varies inference batches at a fixed checkpoint. Borrow uses another run's feedback twice.

\label{app:control}

\begin{table*}[t]\centering\footnotesize
\setlength{\tabcolsep}{1pt}
\begin{tabular*}{\textwidth}{@{\extracolsep{\fill}}llrrrr@{}}\toprule
& Compared with & Domain & ARC joint & ARC disjoint & OBQA joint\\\midrule
Med. & Full pool, constant & $-.12\,[-.97,.68]$ & $5.48\,[3.70,7.35]$ & $5.33\,[3.54,7.18]$ & $11.12\,[7.76,14.84]$\\
 & Full pool, two-stage & $-1.16\,[-1.92,-.38]$ & $.63\,[-.82,2.07]$ & $.60\,[-.84,2.03]$ & $3.68\,[1.44,6.04]$\\
 & Random, mixed & $-1.09\,[-1.88,-.30]$ & $1.37\,[.09,2.65]$ & $1.32\,[.02,2.60]$ & $5.32\,[3.28,7.48]$\\
 & Low perplexity & $.06\,[-.36,.49]$ & $-.09\,[-.60,.43]$ & $-.09\,[-.60,.40]$ & $-.40\,[-1.56,.76]$\\
 & LESS-1C & $.05\,[-.43,.55]$ & $-.29\,[-.95,.38]$ & $-.29\,[-.96,.36]$ & $-.40\,[-1.64,.72]$\\
 & Confidence & $.10\,[-.35,.58]$ & $-.15\,[-.63,.34]$ & $-.14\,[-.64,.34]$ & $-.28\,[-1.28,.64]$\\
 & Domain screen & $-.02\,[-.36,.35]$ & $.09\,[-.44,.62]$ & $.10\,[-.43,.64]$ & $-.36\,[-1.12,.36]$\\
 & Warm feedback & $-.16\,[-.47,.08]$ & $-.09\,[-.78,.61]$ & $-.05\,[-.70,.63]$ & $.04\,[-.60,.76]$\\
\midrule
Law & Full pool, constant & $2.62\,[1.81,3.44]$ & $5.72\,[4.11,7.30]$ & $5.52\,[3.97,7.13]$ & $8.88\,[6.28,11.76]$\\
 & Full pool, two-stage & $-1.29\,[-1.99,-.57]$ & $4.49\,[3.00,6.24]$ & $4.40\,[2.89,6.14]$ & $3.64\,[1.60,5.76]$\\
 & Random, mixed & $-.17\,[-.90,.50]$ & $3.12\,[2.08,4.25]$ & $3.06\,[2.01,4.18]$ & $3.84\,[2.16,5.60]$\\
 & Low perplexity & $.07\,[-.40,.54]$ & $.70\,[-.10,1.49]$ & $.64\,[-.15,1.45]$ & $.76\,[-.52,2.12]$\\
 & LESS-1C & $.10\,[-.27,.44]$ & $-.03\,[-.56,.51]$ & $-.07\,[-.60,.46]$ & $.00\,[-.96,.96]$\\
 & Confidence & $.19\,[-.19,.60]$ & $.10\,[-.46,.65]$ & $.07\,[-.52,.65]$ & $.32\,[-.64,1.24]$\\
 & Domain screen & $-.10\,[-.43,.19]$ & $.15\,[-.38,.67]$ & $.17\,[-.38,.69]$ & $.04\,[-.92,.96]$\\
 & Warm feedback & $.07\,[-.23,.42]$ & $.02\,[-.46,.46]$ & $.03\,[-.41,.48]$ & $-.16\,[-1.24,.88]$\\
\bottomrule\end{tabular*}
\caption{\textbf{Paired differences from each baseline.} We report \method{} minus each alternative in points with pointwise 95\% intervals. Domain gives medical accuracy or legal macro-F1. ARC disjoint excludes nine test items whose stems occurred in construction or development.}
\label{tab:paired_new}
\end{table*}

Gradient matching selects examples jointly \citep{mirzasoleiman2020craig,killamsetty2021gradmatch,deng2024gtp}, while validation data can guide weighting \citep{ren2018reweight} or selection \citep{killamsetty2021glister,wang2025nice}. Training order affects performance \citep{bergsma2026training,jia2026curriculum,dai2026organization}, so we compare methods on identical orders.

Window comparisons fix prompts and quotas. Low perplexity ranks by mean answer log probability. We base RDS and LESS-1C on \citet{xia2024less}. RDS averages cosine similarities between final-token representations of candidates and domain examples. LESS-1C uses one checkpoint per window and averages cosine similarities between Adam-scaled candidate gradients and raw domain gradients over adapter parameters without projection. Our windowed UDS \citep{zou2026online} adds $.0025$ times the mean distance to past selections to the logit nuclear norm, using an $8\times128$ projection and a queue of 1,024.

\paragraph{Uncertainty.}
Table~\ref{tab:paired_new} uses 10,000 paired bootstrap draws of orders and questions, keeping formats together. We group ARC items by normalized lowercase stem and resample orders jointly across domains. For final shortlists we hold questions fixed and average domains before forming paired $t$ intervals over five orders or three pool--order pairs.

\begin{table}[!t]\centering\footnotesize
\setlength{\tabcolsep}{1pt}
\begin{tabular*}{\columnwidth}{@{\extracolsep{\fill}}lrrrrr@{}}\toprule
Rule & Acc. & ARC & Joint & OBQA & Joint\\\midrule
Random, letters & \textbf{47.10} & 75.84 & 57.15 & 73.80 & 47.48\\
Confidence & 46.06 & 76.69 & \textbf{59.54} & 73.80 & 53.36\\
Domain screen & 46.18 & 76.74 & 59.30 & \textbf{74.24} & \textbf{53.44}\\
Unclipped & 46.26 & 76.64 & 59.37 & 73.88 & 52.76\\
Dense & 46.13 & \textbf{76.77} & 59.37 & 74.04 & 52.80\\
Grouped dense & 46.19 & 76.66 & 59.39 & 74.20 & 52.48\\
Grouped sparse & 46.24 & 76.72 & 59.33 & 73.92 & 52.76\\
\method{} & 46.16 & 76.76 & 59.39 & 74.08 & 53.08\\
\midrule
Random & 46.19 & 76.67 & \textbf{59.57} & 74.16 & 53.12\\
Near & \textbf{46.30} & \textbf{76.77} & 59.49 & 74.08 & 53.12\\
Radius & 46.24 & 76.69 & 59.44 & 74.12 & 53.32\\
Cover & 46.12 & 76.59 & 59.32 & \textbf{74.24} & \textbf{53.40}\\
Minimax & 46.24 & 76.71 & 59.40 & 74.08 & 53.24\\
\bottomrule\end{tabular*}
\caption{\textbf{Medical controls over five orders.} Each policy trains its own model. We give original and joint accuracy for each test. The lower panel allows 112 queries per block. Bold marks the best scores in each panel.}
\label{tab:ablate}
\end{table}

\paragraph{Query budgets.}
Scores and rankings estimated from small test sets \citep{perlitz2024efficient,polo2024tiny} can be unreliable for stronger models \citep{zhang2025fewer}. Here we use fewer questions to choose a training block. In Table~\ref{tab:ablate}, Dense and Unclipped read all questions with and without clipping, respectively. Grouped dense and sparse use identical question batches, reading all groups or stopping once the winner is certain (Appendix~\ref{app:clock}). Unread questions retain their warm-up margins. Near prioritizes margins closest to zero and Radius the smallest changes that could flip a vote. Minimax uses Cover's queries to minimize the worst possible deficit. Checkpoint selection uses no extra queries.

\begin{table*}[t]\centering\footnotesize
\setlength{\tabcolsep}{.7pt}
\begin{tabular*}{\textwidth}{@{\extracolsep{\fill}}lrrrrrrrrrrrr@{}}\toprule
&&\multicolumn{5}{c}{Medicine}&\multicolumn{6}{c}{Law}\\
\cmidrule(lr){3-7}\cmidrule(lr){8-13}
&&&\multicolumn{2}{c}{ARC}&\multicolumn{2}{c}{OBQA}&&&\multicolumn{2}{c}{ARC}&\multicolumn{2}{c}{OBQA}\\
\cmidrule(lr){4-5}\cmidrule(lr){6-7}\cmidrule(lr){10-11}\cmidrule(lr){12-13}
Policy & Steps & Acc. & Orig. & Joint & Orig. & Joint & Acc. & F1 & Orig. & Joint & Orig. & Joint\\\midrule
Warm model & 0 & 60.22 & 91.55 & 86.01 & 84.80 & 72.20 & 65.36 & 65.22 & 91.55 & 86.01 & 84.80 & 72.20\\
Full pool & 1024 & 62.07 & 91.95 & 87.63 & 86.40 & 73.13 & 77.79 & 77.80 & 90.70 & 84.10 & 85.33 & 69.07\\\midrule
Pool prefix & 640 & 61.46 & \textbf{92.24} & \textbf{87.34} & 85.93 & 73.47 & 76.16 & 76.15 & 91.10 & 85.32 & 85.07 & 69.27\\
Random, mixed & 640 & 62.63 & 91.98 & 87.17 & 86.07 & 74.40 & \textbf{79.73} & \textbf{79.72} & 90.84 & 84.84 & 85.13 & 69.27\\
Warm feedback & 640 & \textbf{62.67} & 91.89 & 87.26 & \textbf{86.87} & \textbf{76.33} & 79.61 & 79.61 & \textbf{91.27} & \textbf{86.35} & \textbf{85.73} & \textbf{71.93}\\
\method{} & 640 & 62.63 & 91.87 & 87.26 & 86.67 & 76.07 & 79.24 & 79.23 & 91.21 & 86.18 & 85.53 & 71.80\\
\bottomrule\end{tabular*}\par
\begin{tabular*}{\textwidth}{@{\extracolsep{\fill}}lrrrrrr@{}}
&\multicolumn{3}{c}{Medicine}&\multicolumn{3}{c}{Law}\\
\cmidrule(lr){2-4}\cmidrule(lr){5-7}
\method{} minus & Acc. & ARC joint & OBQA joint & F1 & ARC joint & OBQA joint\\\midrule
Random & $.00\,[-.85,.88]$ & $.09\,[-.48,.63]$ & $1.67\,[.33,3.20]$ & $-.49\,[-1.04,.03]$ & $1.34\,[.51,2.30]$ & $2.53\,[.87,4.47]$\\
Warm feedback & $-.03\,[-.50,.43]$ & $.00\,[-.34,.31]$ & $-.27\,[-1.27,.47]$ & $-.37\,[-.77,-.04]$ & $-.17\,[-.74,.28]$ & $-.13\,[-1.00,.60]$\\
\bottomrule\end{tabular*}
\caption{\textbf{Qwen3.5-4B over the first three orders per domain.} Pool prefix stops the full pass at 640 steps. The last three policies share a schedule. Joint requires all five formats. Bold marks maxima at 640 steps. Paired differences include pointwise 95\% intervals.}
\label{tab:transfer_controls}
\end{table*}

\begin{table*}[t]\centering\footnotesize
\setlength{\tabcolsep}{1pt}
\begin{tabular*}{\textwidth}{@{\extracolsep{\fill}}llrrrrrr@{}}\toprule
&&\multicolumn{3}{c}{Choice of training data}&\multicolumn{3}{c}{Mean joint science accuracy, difference in points}\\
\cmidrule(lr){3-5}\cmidrule(lr){6-8}
Pools & Domain & Fixed & Separate & Unique & Warm $-$ Random & \method{} $-$ Warm & \method{} $-$ Random\\\midrule
Main & Medicine & 5/10 & 5/10 & 1.89\% & $3.37\,[2.00,4.78]$ & $-.02\,[-.51,.55]$ & $3.34\,[2.07,4.70]$\\
 & Law & 7/10 & 10/10 & 6.04\% & $3.55\,[2.60,4.56]$ & $-.07\,[-.62,.48]$ & $3.48\,[2.48,4.57]$\\
New & Medicine & 5/6 & 5/6 & 3.06\% & $4.56\,[2.53,6.51]$ & $-.20\,[-.87,.50]$ & $4.36\,[2.41,6.28]$\\
 & Law & 3/6 & 4/6 & 4.43\% & $2.95\,[1.57,4.31]$ & $-.16\,[-.72,.46]$ & $2.78\,[1.44,4.12]$\\
\bottomrule\end{tabular*}
\caption{\textbf{Overlap between selected training sets.} Fixed and Separate count windows where \method{} and Warm choose different blocks from a shared checkpoint or in separate runs, respectively. Unique is the mean fraction of \method{}'s 1,024 examples absent from Warm's separate run. Random mixes prompts. Brackets give paired 95\% intervals.}
\label{tab:matched}
\end{table*}
\subsection{Paired runs with a shared question split}
\label{app:refresh}
Each domain has six pairs of orders. We truncate training prompts from the left but score all CaseHOLD items, including 16 beyond SmolLM2's nominal 8,192-token limit.

\paragraph{Label shifts.} In Table~\ref{tab:refresh} we retain the recipient's question weights and also test equal weights. Bounded reads $S$ in fixed batches. At the second window we rank eligible letter--digit combinations, breaking ties by domain score and proposal order.

\paragraph{Seven strategies.} In Wide (Table~\ref{tab:paired-runs}) we drop the domain screen. Random takes the first half of each shuffled format and sets the label quotas for the other strategies. Confidence uses Equation~\ref{eq:tilt} with zero tilt. Entropy, single-model EL2N \citep{paul2021diet} and least confidence maximize $-\sum_k p_k\log p_k$, $\|e_y-p\|_2$ and $1-\max_k p_k$, respectively. Low perplexity and RDS follow the definitions above. Live predicts votes from the centered trials in Equation~\ref{eq:contrast}. Shift forecasts votes from the label probabilities before training (Appendix~\ref{sec:direction}). We break ties in the order listed in Section~\ref{sec:experiments} and complete all seven blocks.
\paragraph{Paired differences.}
For Table~\ref{tab:refresh} (top) we average differences over domains and both directions per pair for paired $t$ intervals. We compare Warm and Prefix on two pairs, Increment and Rebatch on the other four (16 runs per model). Rebatch splits $S$ after item 279.

\begin{table*}[t]\centering\footnotesize
\setlength{\tabcolsep}{.35pt}
\begin{tabular*}{\textwidth}{@{\extracolsep{\fill}}l*{8}{r}@{\hskip 6pt}*{8}{r}@{}}\toprule
&\multicolumn{8}{c}{Qwen2.5 Wide}&\multicolumn{8}{c}{SmolLM2 Wide}\\
\cmidrule(lr){2-9}\cmidrule(lr){10-17}
&\multicolumn{2}{c}{Reference}&\multicolumn{2}{c}{Domain}&\multicolumn{2}{c}{ARC}&\multicolumn{2}{c}{OBQA}&\multicolumn{2}{c}{Reference}&\multicolumn{2}{c}{Domain}&\multicolumn{2}{c}{ARC}&\multicolumn{2}{c}{OBQA}\\
\cmidrule(lr){2-3}\cmidrule(lr){4-5}\cmidrule(lr){6-7}\cmidrule(lr){8-9}\cmidrule(lr){10-11}\cmidrule(lr){12-13}\cmidrule(lr){14-15}\cmidrule(lr){16-17}
Policy & $S$ & $H$ & Med. & Law & Orig. & Joint & Orig. & Joint & $S$ & $H$ & Med. & Law & Orig. & Joint & Orig. & Joint\\\midrule
Random & $75.38$ & $76.12$ & $46.95$ & $73.51$ & $73.71$ & $55.24$ & $72.82$ & $46.76$ & $39.55$ & $42.39$ & $37.93$ & $68.79$ & $55.43$ & $24.25$ & $55.90$ & $19.18$\\
Confidence & $76.71$ & $76.63$ & $46.19$ & $73.59$ & $74.01$ & $\mathbf{56.48}$ & $72.82$ & $\mathbf{49.87}$ & $\mathbf{43.59}$ & $44.46$ & $37.89$ & $68.68$ & $56.77$ & $\mathbf{29.44}$ & $57.49$ & $\mathbf{27.03}$\\
Entropy & $75.30$ & $75.95$ & $46.92$ & $73.68$ & $73.75$ & $55.30$ & $72.97$ & $47.33$ & $40.87$ & $43.06$ & $\mathbf{38.12}$ & $\mathbf{68.97}$ & $56.28$ & $25.48$ & $56.51$ & $21.39$\\
EL2N & $72.81$ & $73.66$ & $\mathbf{47.21}$ & $73.43$ & $73.36$ & $52.10$ & $71.31$ & $40.22$ & $31.49$ & $34.29$ & $37.23$ & $68.58$ & $52.61$ & $16.42$ & $50.98$ & $12.25$\\
Least conf. & $75.32$ & $75.88$ & $46.91$ & $\mathbf{73.74}$ & $73.67$ & $55.38$ & $\mathbf{73.00}$ & $47.39$ & $41.00$ & $43.23$ & $38.07$ & $68.93$ & $56.36$ & $25.59$ & $56.94$ & $21.42$\\
Low PPL & $76.69$ & $\mathbf{76.72}$ & $46.16$ & $73.49$ & $\mathbf{74.05}$ & $56.35$ & $72.93$ & $49.54$ & $42.72$ & $43.98$ & $37.93$ & $68.41$ & $56.44$ & $28.93$ & $57.33$ & $26.62$\\
RDS & $75.53$ & $76.26$ & $46.91$ & $73.70$ & $73.78$ & $55.47$ & $72.92$ & $46.95$ & $39.72$ & $42.34$ & $37.80$ & $68.86$ & $55.52$ & $23.89$ & $56.12$ & $18.73$\\
\midrule
Shift Live & $75.36$ & $75.95$ & $46.64$ & $73.56$ & $73.77$ & $55.25$ & $72.62$ & $46.65$ & $35.11$ & $37.96$ & $37.62$ & $68.73$ & $53.86$ & $20.39$ & $52.66$ & $15.75$\\
Shift Other & $75.32$ & $75.76$ & $46.85$ & $73.65$ & $73.68$ & $55.05$ & $72.21$ & $46.14$ & $37.16$ & $39.44$ & $37.60$ & $68.69$ & $54.72$ & $22.07$ & $54.13$ & $17.83$\\
\midrule
Live & $76.48$ & $76.61$ & $46.45$ & $73.60$ & $73.88$ & $56.07$ & $72.97$ & $48.80$ & $43.48$ & $\mathbf{44.60}$ & $37.89$ & $68.87$ & $\mathbf{57.06}$ & $28.39$ & $\mathbf{57.73}$ & $26.28$\\
Moved & $76.32$ & $76.51$ & $46.57$ & $73.59$ & $73.88$ & $56.12$ & $72.82$ & $48.91$ & $43.20$ & $44.34$ & $37.90$ & $68.82$ & $56.89$ & $28.42$ & $57.66$ & $26.29$\\
Other & $76.58$ & $76.51$ & $46.20$ & $73.56$ & $73.95$ & $56.30$ & $72.91$ & $49.53$ & $43.33$ & $44.52$ & $37.87$ & $68.89$ & $56.89$ & $28.46$ & $57.47$ & $26.13$\\
Warm & $76.72$ & $76.67$ & $46.13$ & $73.57$ & $73.99$ & $56.41$ & $72.86$ & $49.81$ & $43.48$ & $44.52$ & $37.96$ & $68.68$ & $56.84$ & $29.38$ & $57.48$ & $26.88$\\
Reuse & $76.57$ & $76.69$ & $46.17$ & $73.56$ & $73.95$ & $56.34$ & $72.92$ & $49.46$ & $43.07$ & $44.17$ & $37.95$ & $68.80$ & $56.86$ & $28.27$ & $57.66$ & $26.03$\\
Cached & $76.23$ & $76.43$ & $46.50$ & $73.51$ & $73.80$ & $56.18$ & $72.89$ & $48.93$ & $43.25$ & $44.46$ & $37.99$ & $68.86$ & $56.99$ & $28.65$ & $57.59$ & $26.48$\\
Direct & $\mathbf{76.75}$ & $76.58$ & $46.47$ & $73.57$ & $73.92$ & $56.36$ & $72.75$ & $49.23$ & $43.33$ & $44.54$ & $37.93$ & $68.91$ & $56.94$ & $28.47$ & $57.67$ & $26.28$\\
Copy & $76.67$ & $76.59$ & $46.44$ & $73.57$ & $73.87$ & $56.39$ & $72.87$ & $49.37$ & $43.21$ & $44.33$ & $37.88$ & $68.72$ & $56.88$ & $28.48$ & $57.50$ & $26.24$\\
\bottomrule\end{tabular*}
\begin{tabular*}{.78\textwidth}{@{\extracolsep{\fill}}l*{8}{r}@{}}
&\multicolumn{8}{c}{Qwen2.5 Tight}\\
\cmidrule(lr){2-9}
&\multicolumn{2}{c}{Reference}&\multicolumn{2}{c}{Domain}&\multicolumn{2}{c}{ARC}&\multicolumn{2}{c}{OBQA}\\
Policy & $S$ & $H$ & Med. & Law & Orig. & Joint & Orig. & Joint\\\midrule
Shift Live & $75.38$ & $76.21$ & $46.90$ & $73.61$ & $\mathbf{73.76}$ & $55.41$ & $72.86$ & $46.82$\\
Shift Other & $75.42$ & $76.14$ & $46.95$ & $73.57$ & $73.65$ & $55.31$ & $72.76$ & $46.98$\\
Low perplexity & $75.53$ & $76.17$ & $46.97$ & $73.61$ & $73.67$ & $55.56$ & $\mathbf{72.95}$ & $\mathbf{47.35}$\\
\midrule
Live & $75.43$ & $76.17$ & $46.94$ & $73.55$ & $73.73$ & $55.36$ & $72.73$ & $46.91$\\
Other & $75.52$ & $76.13$ & $\mathbf{47.02}$ & $73.60$ & $73.74$ & $55.43$ & $72.78$ & $46.82$\\
Warm & $75.56$ & $\mathbf{76.30}$ & $46.94$ & $\mathbf{73.62}$ & $73.68$ & $\mathbf{55.68}$ & $72.82$ & $47.33$\\
Reuse & $75.50$ & $76.16$ & $46.99$ & $73.59$ & $\mathbf{73.76}$ & $55.38$ & $72.88$ & $46.90$\\
Cached & $75.42$ & $76.17$ & $46.98$ & $73.52$ & $73.69$ & $55.38$ & $72.78$ & $47.04$\\
Direct & $\mathbf{75.57}$ & $76.27$ & $46.94$ & $73.61$ & $73.69$ & $55.44$ & $72.87$ & $46.94$\\
Copy & $75.45$ & $76.13$ & $46.93$ & $73.54$ & $73.70$ & $55.39$ & $72.84$ & $47.18$\\
\bottomrule\end{tabular*}
\caption{\textbf{Training all seven blocks.} Each panel averages 24 decisions. Random samples within format and Moved averages over eligible donors. Shift uses label biases. The last group uses 32-step trials (Appendix~\ref{app:outcome}). Domain scores give medical accuracy and legal macro-F1. Science scores average both domains under the original prompt and jointly across five formats. Bold marks column maxima within panels.}
\label{tab:paired-runs}
\end{table*}
\subsection{Sources of feedback for competing blocks}
\label{app:outcome}
We train all seven blocks from the same starting state in each run. Table~\ref{tab:paired-runs} varies the sources of starting margins and centered trial effects independently (Equation~\ref{eq:contrast}). The partner is the other order in the pair.
\begin{center}\small
\begin{tabular}{@{}lcc@{}}\toprule
 & \multicolumn{2}{c}{Trial effects}\\
Starting margins & Local & Partner\\\midrule
Local & Live & Reuse\\
Partner & Other & Cached\\\bottomrule
\end{tabular}
\end{center}
Warm combines warm-up margins with local effects. Direct and Copy use uncentered trial scores from the local model and its partner, respectively. Moved takes the winning strategy from outside the pair. In Table~\ref{tab:pilot}, Other model draws winners from the other model in the same domain, excluding the corresponding order pair. All donors includes the target and its partner. In every case the recipient trains on its own examples.

\begin{table*}[t]\centering\footnotesize
\setlength{\tabcolsep}{1pt}
\begin{tabular*}{\textwidth}{@{\extracolsep{\fill}}llrrrrrrrrrrrrr@{}}\toprule
& & \multicolumn{6}{c}{Gains over Uniform and matching effects on $H$} & \multicolumn{7}{c}{Live wins in 12 runs}\\
\cmidrule(lr){3-8}\cmidrule(lr){9-15}
Model & Task & Live & Moved & Kept & Match & Mixed & Contribution & Rand. & Conf. & Ent. & EL2N & LC & PPL & RDS\\\midrule
Qwen2.5 & Med. & \textbf{.663} & .555 & 83.7\% & $.108$\,{\scriptsize[\textminus{}.061,.277]} & 64 & $.089$\,{\scriptsize[\textminus{}.048,.226]} & 0 & 4 & 5 & 0 & 0 & 2 & 1\\
 & Law & \textbf{.786} & .679 & 86.4\% & $.107$\,{\scriptsize[\textminus{}.172,.386]} & 52 & $.100$\,{\scriptsize[\textminus{}.129,.328]} & 1 & 6 & 0 & 0 & 2 & 3 & 0\\
SmolLM2 & Med. & 4.495 & \textbf{4.500} & 100.1\% & $-.005$\,{\scriptsize[\textminus{}.183,.172]} & 0 & $0$\,{\scriptsize[0,0]} & 0 & 8 & 0 & 0 & 0 & 4 & 0\\
 & Law & \textbf{.774} & .243 & 31.4\% & $.531$\,{\scriptsize[\textminus{}.199,1.261]} & 60 & $.529$\,{\scriptsize[\textminus{}.149,1.207]} & 0 & 4 & 3 & 1 & 3 & 0 & 1\\
\bottomrule\end{tabular*}
\caption{\textbf{Which strategies win and where matching helps.} Mixed counts exchanges with exactly one winner in \{Confidence, PPL\}. Contribution sums Live minus Moved over those exchanges and divides by all 120 assignments. The 95\% intervals omit one pair at a time. Wins follow the tie order in Section~\ref{sec:experiments}. LC denotes least confidence.}
\label{tab:mix}
\end{table*}

We grouped Confidence and PPL after observing their performance in the main pool (Tables~\ref{tab:mix} and~\ref{tab:switches}).
\subsection{Additional training pools}

For Table~\ref{tab:settings}, we exclude previously used stems and retain the original references and tests. Each new pool uses one training order and the label-shift rule at both windows.

\subsection{Query costs and numerical agreement}
\label{app:clock}
The totals in Table~\ref{tab:charged} include preparation, initial scoring, prefix training and domain checks.
\paragraph{Fixed query groups.}
We group up to 16 questions by the total width of their weighted vote bounds over remaining block pairs. Dense also reads zero-width items in batches of 128. With fixed groups, Cover and Dense choose the same block in all 20 windows. With flexible batches their states agree in 8/10 medical and 7/9 legal windows before the paths diverge.

\subsection{Block overlap and feedback sources}
\label{app:extra}

\paragraph{Controlling block overlap.}
For Table~\ref{tab:distance}, we pair adjacent confidence scores within label and format. Per format, we fix 64 slots and take the member closer to $.75$ in 192 pairs. Alternatives replace 26, 128 or 256 examples in place across formats. We rank swaps by the change in one label response. Alternatives share half the swaps near the median and take the rest from opposite ends. At the lowest overlap, we maximize separation subject to the domain screen, with a fixed random ranking as a fallback.

\paragraph{Holding out questions at the last decision.}
\label{app:folds}
Here Qwen2.5 uses the full bank for its first choice. We fix the resulting checkpoint and shortlist. For \emph{Reused}, we retain predictions and fill in questions Cover skipped. For \emph{New splits}, we fix batches and randomly halve the 1,118 stems 1,024 times. Each half selects the final block and the other evaluates it. Table~\ref{tab:times} averages both directions and all splits. We assess agreement on all 1,119 questions.
\begin{center}\footnotesize
\begin{tabular*}{\columnwidth}{@{\extracolsep{\fill}}llrr@{}}\toprule
Agree & Split & Best block & Regret (votes)\\\midrule
Warm & Warm & 3/16 & 5.88\\
Warm & Measured & 4/16 & 4.94\\
Live & Measured & 10/16 & 1.19\\
Equal & Measured & \textbf{16/16} & \textbf{0.00}\\
\bottomrule\end{tabular*}
\end{center}
Best block credits ties. Regret is the difference in weighted votes between the best block and the selected block.
\begin{table}[!t]\centering\footnotesize
\setlength{\tabcolsep}{.65pt}
\begin{tabular*}{\columnwidth}{@{\extracolsep{\fill}}lrr@{}}\toprule
Reused & Hard & Soft\\\midrule
Gap & $-17.3\,[-24.2,-10.4]$ & $-17.5\,[-24.1,-10.9]$\\
Regret & $.50\,[-2.25,3.25]$ & $-.19\,[-2.86,2.48]$\\
Science & $-.12\,[-.27,.04]$ & $-.02\,[-.29,.25]$\\
\midrule
New splits & Hard & Soft\\\midrule
Selected & $.109\,[-.066,.283]$ & $.153\,[-.036,.342]$\\
Held & $.039\,[-.125,.203]$ & $.070\,[-.115,.255]$\\
Drop & $.070\,[.043,.096]$ & $.084\,[.053,.114]$\\ \bottomrule
\end{tabular*}
\caption{\textbf{Updating the margins.} Hard counts votes and Soft smooths them. Reused gives Live minus Prefix for absolute gap error and regret (votes) and joint accuracy (points). New splits gives Live minus Warm in points. Drop is Selected minus Held. We average domains for paired 95\% $t$ intervals over eight orders.}
\label{tab:times}
\end{table}

\paragraph{Ranking stable and variable pairs.}\label{app:ranking}
We exclude the donor's and target's order pairs. A strategy pair is stable if the mean sign of its final $S$ score difference across remaining orders has magnitude at least $.6$. For the exploratory pointwise intervals we recompute groups after each deletion, pooling comparisons with unequal $H$ scores across assignments. Among variable pairs, Top includes at least one predicted winner and Rest includes neither. Direct uses uncentered trials on variable pairs.
\begin{center}\footnotesize
\setlength{\tabcolsep}{.5pt}
\begin{tabular*}{\columnwidth}{@{\extracolsep{\fill}}llrrr@{}}\toprule
Model & Pairs & Local & Moved & Gap [95\% CI]\\\midrule
Qwen2.5 & Stable & \textbf{80.6} & 77.1 & $3.5\,[-1.8,8.7]$\\
 & Variable & \textbf{62.3} & 49.2 & $13.1\,[-0.1,26.3]$\\
 & Top & \textbf{63.0} & 48.5 & $14.5\,[-5.1,34.1]$\\
 & Rest & \textbf{61.7} & 49.8 & $11.9\,[1.6,22.3]$\\
 & Top$-$Rest & --- & --- & $2.5\,[-14.1,19.2]$\\
 & Var.$-$St. & --- & --- & $9.7\,[-6.7,26.0]$\\
 & Direct & \textbf{56.0} & 51.2 & $4.8\,[-8.2,17.8]$\\
\midrule
SmolLM2 & Stable & \textbf{89.8} & 85.3 & $4.5\,[-4.5,13.6]$\\
 & Variable & \textbf{64.0} & 55.1 & $8.9\,[0.5,17.3]$\\
 & Top & \textbf{62.5} & 56.3 & $6.2\,[-12.2,24.6]$\\
 & Rest & \textbf{65.1} & 54.3 & $10.8\,[-1.2,22.8]$\\
 & Top$-$Rest & --- & --- & $-4.6\,[-30.0,20.8]$\\
 & Var.$-$St. & --- & --- & $4.4\,[-9.0,17.7]$\\
 & Direct & \textbf{63.0} & 54.4 & $8.6\,[-2.2,19.4]$\\
\bottomrule\end{tabular*}
\end{center}
\paragraph{Sharing feedback across training orders.}
For Table~\ref{tab:paths} we pair eight target orders with the first eight donor orders in each domain by index. Both policies use the target's warm-up margins, weights and domain predictions and clip only the first update. We average domains within orders for paired $t$ intervals.

\begin{table}[t]\centering\footnotesize
\setlength{\tabcolsep}{.5pt}
\begin{tabular*}{\columnwidth}{@{\extracolsep{\fill}}lrrrr@{}}\toprule
Both steps & $H$ & vs.\ Borrow [95\% CI] & Sci. & Sec.\\\midrule
Live & 76.42 & $-.19\,[-.44,.07]$ & 53.29 & 137.3\\
Borrow & \textbf{76.60} & --- & \textbf{53.37} & 130.1\\
Warm & 76.35 & $-.26\,[-.62,.11]$ & 53.27 & 130.4\\
Confidence & 76.37 & $-.23\,[-.46,.00]$ & 53.29 & \textbf{115.2}\\
\midrule
\multicolumn{2}{l}{Absolute change on $H$} & Mean & \multicolumn{2}{c}{Loss $>.5$}\\
\multicolumn{2}{l}{Borrow, medicine} & .36 & \multicolumn{2}{c}{1/8}\\
\multicolumn{2}{l}{Borrow, law} & .46 & \multicolumn{2}{c}{1/8}\\
\multicolumn{2}{l}{Repeat Live} & .48 & \multicolumn{2}{c}{---}\\
\multicolumn{2}{l}{Repeat Borrow} & .26 & \multicolumn{2}{c}{---}\\
\bottomrule\end{tabular*}
\caption{\textbf{Accuracy and cost of borrowing feedback.} The upper panel adds two baselines in a separate run of the two-window experiment (Table~\ref{tab:refresh}). A100 times exclude donor training and testing. The lower panel compares Live and Borrow by domain and measures variation across repetitions for each policy.}
\label{tab:control}
\end{table}
\begin{table}[!t]\centering\footnotesize
\setlength{\tabcolsep}{.5pt}
\begin{tabular*}{\columnwidth}{@{\extracolsep{\fill}}lrrrrrr@{}}\toprule
&&&\multicolumn{2}{c}{ARC}&\multicolumn{2}{c}{OBQA}\\
\cmidrule(lr){4-5}\cmidrule(lr){6-7}
Policy & $H$ & Task & Orig. & Joint & Orig. & Joint\\\midrule
\multicolumn{7}{@{}l}{\emph{Medicine}}\\
Live$^*$ & 79.04 & \textbf{46.56} & 76.55 & \textbf{59.48} & 73.60 & \textbf{53.00}\\
Borrow$^*$ & \textbf{79.06} & 46.45 & \textbf{76.57} & 59.43 & \textbf{73.78} & 52.93\\
\cmidrule{1-7}
Live & 78.93 & \textbf{46.52} & 76.48 & 59.40 & 73.60 & 53.23\\
Borrow & 79.14 & 46.37 & 76.62 & \textbf{59.66} & 73.85 & 53.25\\
Warm & 79.09 & 46.40 & \textbf{76.71} & 59.49 & \textbf{73.93} & \textbf{53.43}\\
Confidence & \textbf{79.23} & 46.36 & 76.57 & \textbf{59.66} & 73.80 & 53.15\\
\midrule
\multicolumn{7}{@{}l}{\emph{Law}}\\
Live$^*$ & 73.85 & \textbf{73.74} & 71.37 & 53.18 & \textbf{72.33} & 47.00\\
Borrow$^*$ & \textbf{74.05} & 73.53 & \textbf{71.54} & \textbf{53.47} & 72.08 & \textbf{47.20}\\
\cmidrule{1-7}
Live & 73.90 & 73.65 & 71.35 & 53.30 & \textbf{72.48} & \textbf{47.25}\\
Borrow & \textbf{74.06} & 73.64 & 71.37 & \textbf{53.40} & 72.38 & 47.15\\
Warm & 73.60 & \textbf{73.70} & 71.26 & 53.17 & 71.95 & 47.00\\
Confidence & 73.52 & 73.59 & \textbf{71.50} & 53.25 & 71.70 & 47.08\\
\bottomrule\end{tabular*}
\caption{\textbf{Borrowing at both windows.} Stars mark the two-policy comparison in Table~\ref{tab:refresh}. The other rows compare four policies on the same orders (Table~\ref{tab:control}). Task gives medical accuracy or legal macro-F1. Borrowing saves two local evaluations, which take 7.28 seconds on average.}
\label{tab:paths}
\end{table}

With the same training order, Live and Borrow replace 5.3\% and 4.2\% of their own selections across repetitions. Changing the source of feedback replaces a similar fraction (Table~\ref{tab:refresh}).

\begin{table}[!tb]\centering\footnotesize
\setlength{\tabcolsep}{1pt}
\begin{tabular*}{\columnwidth}{@{\extracolsep{\fill}}llrrrr@{}}\toprule
 & Domain & Switch & W/T/L & $S\to H$ & $S\to$ Tests\\\midrule
Qwen2.5 & Med. & 88 & 59/12/17 & 44/64 & 21/64\\
 & Law & 86 & 41/0/45 & 38/45 & 40/45\\
SmolLM2 & Med. & 60 & 22/16/22 & 10/32 & 17/32\\
 & Law & 98 & 54/9/35 & 41/52 & 39/52\\
\bottomrule\end{tabular*}
\caption{\textbf{When winners differ.} Each row covers 120 assignments sharing runs. W/T/L counts Live wins, ties and losses on $H$ among switches. The last columns show the fraction of strict $S$ wins that transfer.}
\label{tab:switches}
\end{table}
\subsection{Short training trials}\label{app:pilot}
Trials run for 8 or 32 updates on each block. For the first two Qwen2.5 Wide pairs, we restart the full 64 updates from the pretrial checkpoint. Otherwise we continue to step 64. Table~\ref{tab:cohorts} compares donors within each protocol.
\begin{table}[t]\centering\footnotesize
\setlength{\tabcolsep}{1.5pt}
\begin{tabular*}{\columnwidth}{@{\extracolsep{\fill}}lrrrr@{}}\toprule
Final branch & Pairs & Donors & Live & Moved\\\midrule
Separate training & 2 & 2 & \textbf{0.954} & 0.812\\
Continue trial & 4 & 6 & \textbf{0.610} & 0.521\\
\bottomrule\end{tabular*}
\caption{\textbf{Restarting or continuing a trial.} Gains on $H$ over a uniform draw. Donors come from other order pairs in the same group.}
\label{tab:cohorts}
\end{table}

Tight and Wide share Qwen2.5 checkpoints. We average pairwise accuracy within lists, excluding lists with only ties.
\paragraph{Accuracy of one exchange.}\label{app:precision}
Each domain has ten balanced plans. Sign counts how often the 100 combinations recover the sign of the exact matching gain. P95 and Max. give the 95th percentile and maximum absolute errors in points. With the exact uniform mean, all combinations give positive estimates of $D$.
\begin{center}\footnotesize
\begin{tabular*}{\columnwidth}{@{\extracolsep{\fill}}llrrr@{}}\toprule
Model & Outcome & Sign & P95 & Max.\\\midrule
Qwen2.5 & $H$ & 88/100 & .165 & .241\\
 & Tests & 79/100 & .197 & .355\\
SmolLM2 & $H$ & 100/100 & .221 & .262\\
 & Tests & 60/100 & .118 & .144\\
\bottomrule\end{tabular*}
\end{center}
\paragraph{Transfer across pools.}
We exclude prior stems and validation items, then draw six disjoint MedMCQA pools of 8,192. The three legal pools in Table~\ref{tab:settings} use new orders. Past averages each recipient's scores over the twelve original Qwen2.5 winners in its domain, retaining repetitions even when omitting pools. In Table~\ref{tab:pooldetails}, Same pool borrows trials from the other order. Cross, Moved and Rematched average $C_d$, $M_d$ and $R_d$ over donors from other pools.

\paragraph{Cost of sharing trials.}\label{app:sharing}
A100 times include warm-up, proposals and local scoring but exclude loading, tokenization and tests. We run seven trials for Live and two for \emph{Pair only}, then continue training on the winning block. Here Reuse borrows trials across pools, trains one full block and adds $T_{\rm donor}/n$ for a new donor shared by $n$ targets. Losses compare each rule with Live on $H$.
\begin{center}\footnotesize
\setlength{\tabcolsep}{1pt}
\begin{tabular*}{\columnwidth}{@{\extracolsep{\fill}}lrr@{}}\toprule
 & Medicine & Law\\\midrule
Live (s) & 156.3 & 269.5\\
Reuse, prior donor (s) & 108.2 & 192.2\\
Donor alone (s) & 148.9 & 257.2\\
Reuse, new donor (s) & 257.2 & 449.4\\
\midrule
Reuse, loss $>.5$ & 12/120 & 3/24\\
Reuse, worst loss & 4.44 & 2.28\\
Moved, loss $>.5$ & 20/120 & 0/24\\
Moved, worst loss & 5.81 & .34\\
\bottomrule\end{tabular*}
\end{center}

Sharing saves time when $n>T_{\rm donor}/(T_{\rm live}-T_{\rm reuse})$. At the measured costs, both domains require at least four targets.
\paragraph{Matching across pools.}
For donor $d$, each recipient gets each slot with probability $1/m$ under a uniform permutation, yielding $R_d$ in Equation~\ref{eq:cross}. Permuting within pools gives $B_d$, the mean of the original and swapped scores in each pool, averaged over pools. Thus $C_d-R_d=(C_d-B_d)+(B_d-R_d)$. On medical $H$, the means are $-.020\,[-.091,.050]$ within pools and $.008\,[-.068,.083]$ across pools. In law, the corresponding estimates are $-.017$ and $.065$. Omitting one legal pool leaves a single recipient pool per donor, so $B_d=R_d$ in every jackknife sample.

In M4.1, EL2N beats Confidence by two votes. Of 120 medical assignments, Moved selects EL2N ten times and Cross twice. Excluding M4 leaves 80 assignments. Omitting any other pool leaves the mean advantage of Cross over Moved on $H$ between $.285$ and $.396$.
\subsection{Exchanges at both windows}\label{app:sequence}
Each window in M1--M4 uses seven 32-step trials. The first swap changes six first choices and four next winners in eight runs. A second-window swap changes all eight choices after local first choices and six after a first swap. In M3 both runs now favor Confidence.
Let $g_{xy}$ average the two orders in a pool, with $0$ for keep and $1$ for swap at each window. For fixed $x$, $g_{x0}-g_{x1}$ measures the benefit of keeping the second winner. The interaction
\[
 I=(g_{00}-g_{01})-(g_{10}-g_{11})
\]
measures how this benefit depends on the first decision. The difference $g_{00}-g_{10}$ includes changes in how often each strategy wins later. We use one difference per pool for each pointwise paired $t$ interval.

\paragraph{Changes by pool.}
First and Next count changes at each window due to the first swap. The remaining columns give $H$ by path.
\begin{center}\footnotesize
\setlength{\tabcolsep}{1pt}
\begin{tabular*}{\columnwidth}{@{\extracolsep{\fill}}lrrrrrr@{}}\toprule
Pool & First & Next & $00$ & $01$ & $10$ & $11$\\\midrule
M1 & 0/2 & 0/2 & \textbf{80.35} & 80.13 & \textbf{80.35} & 80.13\\
M2 & 2/2 & 1/2 & 79.67 & 79.67 & 79.27 & \textbf{79.90}\\
M3 & 2/2 & 1/2 & 79.04 & 79.04 & \textbf{79.10} & \textbf{79.10}\\
M4 & 2/2 & 2/2 & 79.50 & 79.38 & \textbf{79.90} & \textbf{79.90}\\
\bottomrule\end{tabular*}
\par\medskip
\begin{tabular*}{\columnwidth}{@{\extracolsep{\fill}}lrrr@{}}\toprule
Contrast & $H$ & Tests & Medical\\\midrule
$00-01$ & $.09\,[-.09,.26]$ & $.14\,[-.11,.38]$ & $.22\,[.15,.29]$\\
$10-11$ & $-.10\,[-.68,.48]$ & $-.03\,[-.57,.51]$ & $.07\,[-.06,.21]$\\
$00-10$ & $-.01\,[-.53,.51]$ & $-.56\,[-1.57,.46]$ & $.29\,[-.12,.71]$\\
$00-11$ & $-.11\,[-.54,.31]$ & $-.59\,[-2.05,.88]$ & $.37\,[.01,.73]$\\
$I$ & $.19\,[-.29,.66]$ & $.17\,[-.31,.65]$ & $.14\,[-.02,.30]$\\
\bottomrule\end{tabular*}
\par\medskip
\begin{tabular*}{\columnwidth}{@{\extracolsep{\fill}}lrrrr@{}}\toprule
& \multicolumn{2}{c}{ARC} & \multicolumn{2}{c}{OBQA}\\
\cmidrule(lr){2-3}\cmidrule(lr){4-5}
Path & Orig. & Joint & Orig. & Joint\\\midrule
$00$ & 76.13 & 59.22 & 73.90 & 50.90\\
$01$ & 76.17 & 59.07 & 74.00 & 50.78\\
$10$ & \textbf{76.39} & \textbf{59.63} & \textbf{74.22} & 51.60\\
$11$ & 76.02 & 59.36 & 74.20 & \textbf{51.93}\\
\bottomrule\end{tabular*}
\end{center}
\subsection{Alternative decisions and scores}
\label{app:formats}
\paragraph{Choosing a replacement.}
Starting with the domain leader, we add six blocks maximizing minimum distance from prior label shifts (Euclidean distance, ties by domain rank). The best remaining warm-up forecast on $S$ challenges the leader. We add the full margin change to both forecasts and keep the leader on ties. We average two minibatch orders per prefix. For Qwen3.5 we combine two groups of three and five prefixes. We recompute choices using only $S$ from full-bank predictions (Table~\ref{tab:requested}, Appendix~\ref{app:override}).
\begin{table}[t]\centering\footnotesize
\setlength{\tabcolsep}{1pt}
\begin{tabular*}{\columnwidth}{@{\extracolsep{\fill}}llrrrr@{}}\toprule
Model & Score & Keep & Replace & Local & Moved\\\midrule
Qwen2.5 & $H$ & 76.61 & 76.58 & \textbf{76.68} & 76.59\\
 & Orig. & 73.53 & \textbf{73.67} & 73.61 & 73.64\\
 & Tests & 52.47 & 52.53 & \textbf{52.54} & 52.51\\
 & Med. & 46.06 & 46.09 & \textbf{46.12} & 46.08\\
 & Law & \textbf{73.34} & 73.25 & 73.28 & 73.29\\
\midrule
Qwen3.5 & $H$ & 93.96 & 93.82 & \textbf{93.98} & 93.89\\
 & Orig. & \textbf{88.81} & 88.76 & 88.78 & 88.78\\
 & Tests & 80.02 & 80.04 & \textbf{80.11} & 80.01\\
 & Med. & 62.23 & 62.08 & \textbf{62.24} & 62.18\\
 & Law & 79.25 & \textbf{79.35} & 79.33 & 79.31\\
\bottomrule\end{tabular*}
\par\smallskip
\begin{tabular*}{\columnwidth}{@{\extracolsep{\fill}}llrrrr@{}}\toprule
Model & Task & Requests & $\bar d_0$ & $\bar d_1$ & Match\\\midrule
Qwen2.5 & Med. & 4/5 & $-.170$ & $.170$ & $.068$\\
 & Law & 3/5 & $-.398$ & $-.019$ & $.114$\\
Qwen3.5 & Med. & 2/8 & $-.196$ & $-.141$ & $.012$\\
 & Law & 5/8 & $-.501$ & $.131$ & $.169$\\
\bottomrule\end{tabular*}
\caption{\textbf{Replacing the default.} The upper panel gives first-window scores. Keep always takes the domain leader and Replace always takes the local alternative. The lower panel compares both trained blocks at each prefix. We average the change in $H$ separately for prefixes that keep the default ($\bar d_0$) and those that request replacement ($\bar d_1$).}
\label{tab:requested}
\end{table}
\paragraph{Alternatives to centered votes.}
Shift adds the full change in margins since warm-up to each Wide block's initial label forecast. Loss minimizes mean cross-entropy over valid labels, weighting questions equally. For trial $i$, let $m_{izfv}$ be the correct label's margin over rival $v$ in format $f$. We compute
\[
\ell_i=\frac{1}{3|S|}\sum_{z\in S,f}
\log\Big(1+\sum_{v\ne y_z}\exp(-m_{izfv})\Big).
\]
We compare both rules with Live using the same completed branches and eligible donors (Table~\ref{tab:extra-rules}).

\paragraph{Retention and new learning.}
Qwen2.5 and SmolLM2 initially average 318 and 56.2 correct answers on $H$. Let $k,u,b$ count correct answers at warm-up, at the end and at both stages. For $n=560$, weighted accuracy satisfies
\[
 w=\frac{2b+(u-b)}{2k+(n-k)}
 \quad\Rightarrow\quad b=(n+k)w-u.
\]
We report $b/k$ and $(u-b)/(n-k)$ as percentages. Only one integer $k$ per run yields integer $b$ with $0\le b\le k$ and $0\le u-b\le n-k$ for all unrounded block scores. In law, SmolLM2 averages 55.75 correct answers at warm-up. Matching preserves an extra $.78\,[.08,1.49]$ per run, or $1.39\,[.11,2.68]$ points on these questions.

\paragraph{Scoring the same questions.}
Table~\ref{tab:formats} compares unweighted $H$ with joint accuracy across three or five formats. Lost is the fraction of items answered correctly on the original prompt but missed in another format.
\paragraph{Using two trials.}
\emph{Pair only} resolves ties in favor of Confidence. It differs from Filter in 8/24 Qwen2.5 and 7/24 SmolLM2 runs, all seven in medicine for SmolLM2. In additional medical and legal pools, choices differ in 5/12 and 2/6 runs. Matching gains on $H$ are $-.101\,[-.229,.028]$ and $-.081\,[-.189,.027]$, respectively.
\begin{table*}[p]\centering\footnotesize
\begin{minipage}[t]{\columnwidth}\vspace{0pt}\centering\footnotesize
\setlength{\tabcolsep}{.55pt}
\begin{tabular*}{\columnwidth}{@{\extracolsep{\fill}}lrrrrrr@{}}\toprule
&\multicolumn{3}{c}{Medicine}&\multicolumn{3}{c}{Law}\\
\cmidrule(lr){2-4}\cmidrule(lr){5-7}
Rule & Acc. & ARC & OBQA & F1 & ARC & OBQA\\\midrule
Full & 46.51 & 54.41 & 43.27 & 70.83 & 46.05 & 34.67\\
Mixed random & \textbf{47.66} & 56.74 & 46.40 & \textbf{73.28} & 49.57 & 42.47\\
Warm feedback & 46.82 & \textbf{59.33} & \textbf{52.93} & 73.26 & 51.73 & \textbf{46.20}\\
\method{} & 46.58 & 58.93 & \textbf{52.93} & 73.23 & \textbf{52.08} & 45.53\\
\bottomrule\end{tabular*}
\caption{\textbf{Additional Qwen2.5 pools.} Full uses a constant learning rate. ARC and OBQA require success in all formats. Bold marks column maxima.}
\label{tab:settings}
\par\medskip
\setlength{\tabcolsep}{.85pt}
\begin{tabular*}{\columnwidth}{@{\extracolsep{\fill}}lrrrr@{}}\toprule
&\multicolumn{2}{c}{Medicine}&\multicolumn{2}{c}{Law}\\
\cmidrule(lr){2-3}\cmidrule(lr){4-5}
Rule & Select & Total & Select & Total\\\midrule
Random & \textbf{.01} & \textbf{74.44} & \textbf{.01} & \textbf{157.32}\\
Confidence & 4.04 & 77.38 & 20.58 & 177.47\\
Domain screen & 4.03 & 77.76 & 20.54 & 177.66\\
LESS-1C & 16.90 & 84.37 & 76.18 & 209.79\\
Warm feedback & 4.11 & 86.38 & 20.84 & 182.99\\
\method{} & 7.54 & 89.68 & 24.66 & 187.59\\
\bottomrule\end{tabular*}
\caption{\textbf{Timing the main Qwen2.5 runs.} We report selection and total time in A100 seconds. With fixed question groups, Cover takes 8.9 seconds in medicine and 25.3 in law, compared with 23.4 and 40.4 for Dense.}
\label{tab:charged}
\par\medskip
\setlength{\tabcolsep}{.55pt}
\begin{tabular*}{\columnwidth}{@{\extracolsep{\fill}}l*{9}{r}@{}}\toprule
& & \multicolumn{2}{c}{Votes} & \multicolumn{2}{c}{Science} & \multicolumn{2}{c}{Med.} & \multicolumn{2}{c}{Law}\\
\cmidrule(lr){3-4}\cmidrule(lr){5-6}\cmidrule(lr){7-8}\cmidrule(lr){9-10}
Slots & Span & L & S & L & S & L & S & L & S\\\midrule
486 & .72 & $2.67$ & $\mathbf{2.83}$ & $.26$ & $\mathbf{.40}$ & $-.22$ & $-.30$ & $-.08$ & $-.08$\\
384 & .95 & $\mathbf{4.33}$ & $1.00$ & $\mathbf{.26}$ & $.17$ & $-.28$ & $-.28$ & $-.12$ & $-.004$\\
256 & 1.00 & $\mathbf{5.50}$ & $2.83$ & $\mathbf{.26}$ & $.08$ & $-.46$ & $-.46$ & $-.13$ & $\mathbf{.07}$\\
\bottomrule\end{tabular*}
\caption{\textbf{Varying block overlap.} The first column counts shared examples out of 512. Span averages the range of science scores over six candidate lists. Bold marks gains over both alternatives for Live (L) and Soft (S) relative to Warm.}
\label{tab:distance}

\par\medskip
\setlength{\tabcolsep}{.6pt}
\begin{tabular*}{\columnwidth}{@{\extracolsep{\fill}}llrr@{}}\toprule
Model & Score & Live $-$ Conf. & Live $-$ Moved\\\midrule
Qwen2.5 & $H$ & $-.01\,[-.26,.24]$ & $.11\,[-.06,.28]$\\
 & Plain $H$ & $.02\,[-.25,.30]$ & $.13\,[-.05,.31]$\\
 & Orig. & $.01\,[-.08,.11]$ & $.07\,[-.07,.22]$\\
 & Three & $-.52\,[-1.12,.08]$ & $.07\,[-.12,.26]$\\
 & Five & $-.74\,[-1.51,.03]$ & $-.08\,[-.31,.14]$\\
 & Lost & $.75\,[-.08,1.58]$ & $.16\,[-.03,.35]$\\
\midrule
SmolLM2 & $H$ & $.14\,[-.39,.66]$ & $.26\,[-.09,.62]$\\
 & Plain $H$ & $.06\,[-.42,.54]$ & $.22\,[-.15,.59]$\\
 & Orig. & $.27\,[-.15,.69]$ & $.13\,[-.16,.41]$\\
 & Three & $-.13\,[-.67,.41]$ & $.16\,[-.15,.47]$\\
 & Five & $-.90\,[-1.88,.09]$ & $-.02\,[-.35,.31]$\\
 & Lost & $1.16\,[.15,2.18]$ & $.15\,[-.05,.34]$\\
\bottomrule\end{tabular*}
\caption{\textbf{Sensitivity to scoring.} We report differences in points with paired 95\% intervals. Lost equals Orig. minus Five, so lower is better.}
\label{tab:formats}
\end{minipage}\hfill\begin{minipage}[t]{\columnwidth}\vspace{0pt}\centering\footnotesize
\par\medskip
\setlength{\tabcolsep}{.5pt}
\begin{tabular*}{\columnwidth}{@{\extracolsep{\fill}}lrrrrrr@{}}\toprule
& & &\multicolumn{2}{c}{ARC}&\multicolumn{2}{c}{OBQA}\\
\cmidrule(lr){4-5}\cmidrule(lr){6-7}
Medicine & $S$ & Acc. & Orig. & Joint & Orig. & Joint\\\midrule
Uniform & 79.02 & \textbf{46.98} & 76.13 & 58.75 & 73.52 & 49.80\\
Confidence & 79.77 & 46.44 & \textbf{76.43} & \textbf{60.06} & 74.13 & \textbf{53.95}\\
PPL & 79.74 & 46.38 & 76.35 & 59.85 & 74.18 & 53.50\\
Coin & 79.75 & 46.41 & 76.39 & 59.95 & 74.16 & 53.72\\
Filter & \textbf{79.87} & 46.39 & 76.34 & 60.05 & \textbf{74.23} & 53.88\\
Pair only & 79.74 & 46.43 & 76.33 & 59.95 & 74.12 & 53.67\\
Live & 79.50 & 46.76 & 76.21 & 59.56 & 73.80 & 51.58\\
Same pool & 79.38 & 46.96 & 76.29 & 59.41 & 74.08 & 51.22\\
Cross & 79.48 & 46.85 & 76.24 & 59.50 & 73.93 & 51.85\\
Moved & 79.28 & 46.82 & 76.24 & 59.27 & 73.78 & 51.35\\
Rematched & 79.50 & 46.85 & 76.24 & 59.62 & 73.90 & 51.88\\
\midrule Law & $S$ & F1 & Orig. & Joint & Orig. & Joint\\\midrule
Uniform & 70.23 & 73.45 & 71.10 & 50.20 & 70.96 & 41.84\\
Confidence & 73.10 & \textbf{73.49} & 71.77 & \textbf{52.82} & 70.93 & 45.33\\
PPL & 73.04 & 73.36 & \textbf{71.84} & 52.28 & 71.07 & 44.73\\
Coin & 73.07 & 73.43 & 71.81 & 52.55 & 71.00 & 45.03\\
Filter & \textbf{73.23} & 73.46 & 71.77 & 52.77 & 71.23 & \textbf{45.37}\\
Pair only & 73.12 & 73.44 & 71.73 & 52.67 & 71.03 & 45.13\\
Live & \textbf{73.23} & 73.46 & 71.77 & 52.77 & 71.23 & \textbf{45.37}\\
Same pool & 72.49 & 73.36 & 71.77 & 52.22 & \textbf{71.27} & 44.63\\
Cross & 72.85 & \textbf{73.49} & 71.68 & 52.18 & 71.20 & 44.67\\
Moved & 73.08 & 73.45 & 71.79 & 52.60 & 70.97 & 45.08\\
Rematched & 72.71 & 73.47 & 71.67 & 52.20 & 71.00 & 44.57\\
\bottomrule\end{tabular*}
\caption{\textbf{Transfer across pools on Qwen2.5.} For Table~\ref{tab:pools}, we average each benchmark over two orders per pool, then over six medical or three legal pools.}
\label{tab:pooldetails}

\par\medskip
\setlength{\tabcolsep}{.6pt}
\begin{tabular*}{\columnwidth}{@{\extracolsep{\fill}}llrrr@{}}\toprule
Model & Rule & $H$ & Match, $H$ & Match, Tests\\\midrule
Qwen2.5 & Live & 76.61 & $.11\,[-.06,.28]$ & $-.08\,[-.31,.14]$\\
 & Loss & 75.71 & $.20\,[-.20,.60]$ & $.12\,[-.20,.44]$\\
 & Shift & 75.95 & $.10\,[-.19,.38]$ & $.08\,[-.34,.51]$\\
 & Pair & \textbf{76.66} & $.01\,[-.07,.09]$ & $-.04\,[-.10,.03]$\\
\midrule
SmolLM2 & Live & \textbf{44.60} & $.26\,[-.09,.62]$ & $-.02\,[-.35,.31]$\\
 & Loss & 42.62 & $.19\,[-.23,.60]$ & $.24\,[-.13,.62]$\\
 & Shift & 37.96 & $-.39\,[-.98,.21]$ & $-.15\,[-.57,.26]$\\
 & Pair & 44.46 & $-.05\,[-.09,-.02]$ & $-.02\,[-.08,.05]$\\
\bottomrule\end{tabular*}
\caption{\textbf{Changing the decision rule.} $H$ reports weighted accuracy (\%). Match compares each rule with its own exchanged choices in points with paired 95\% intervals. Pair uses the two trials in Table~\ref{tab:menu}.}
\label{tab:extra-rules}

\par\medskip
\setlength{\tabcolsep}{.6pt}
\begin{tabular*}{\columnwidth}{@{\extracolsep{\fill}}lrrrrrr@{}}\toprule
 & \multicolumn{3}{c}{Medicine} & \multicolumn{3}{c}{Law}\\\midrule
Rule & Sec. & Tests & Acc. & Sec. & Tests & F1\\\midrule
Confidence & \textbf{104.6} & \textbf{57.01} & 46.44 & \textbf{187.3} & \textbf{49.07} & \textbf{73.49}\\
Pair only & 119.2 & 56.81 & 46.43 & 213.0 & 48.90 & 73.44\\
Live & 156.3 & 55.57 & \textbf{46.76} & 269.5 & \textbf{49.07} & 73.46\\
\bottomrule\end{tabular*}
\caption{\textbf{Cost per run.} For the pools in Table~\ref{tab:pools}, we sum measured A100 seconds across stages, charging each rule the same proposal cost. Scores cover the full benchmarks in Table~\ref{tab:pooldetails}.}
\label{tab:practice}

\end{minipage}
\end{table*}